\pdfoutput=1
\documentclass[10pt,twocolumn,letterpaper]{article}

\usepackage[T1]{fontenc}
\usepackage[pagenumbers]{cvpr}

\usepackage{cuted}
\usepackage{caption}
\usepackage{booktabs}
\usepackage{multirow}
\usepackage{amsmath,amssymb}
\usepackage{xspace}
\usepackage{graphicx}
\usepackage{xcolor}
\usepackage{colortbl}
\newcommand{\ph}{\textcolor{gray}{--}}
\newcommand{\ours}{Ours\xspace}

\newcommand{\cd}{CD$\times 10^{3}$\xspace}
\newcommand{\Xp}{\mathbf{X}_p}
\newcommand{\Yp}{\mathbf{Y}_p}
\newcommand{\Ap}{\mathbf{A}_p}
\newcommand{\Xq}{\mathbf{X}_q}
\newcommand{\x}{\mathbf{x}}
\newcommand{\y}{\mathbf{y}}
\newcommand{\dd}{\mathbf{d}}
\newcommand{\aaa}{\mathbf{a}}
\newcommand{\T}{\mathcal{T}}
\newcommand{\R}{\mathbb{R}}

\definecolor{cvprblue}{rgb}{0.21,0.49,0.74}
\usepackage[pagebackref,breaklinks,colorlinks,allcolors=cvprblue]{hyperref}

\def\confName{CVPR}
\def\confYear{2027}

\title{Field-PIC: Point Cloud In-Context Learning via Field Transfer}

\author{Chun Xie \qquad Itaru Kitahara\\
University of Tsukuba\\
{\tt\small \{xie.chun, kitahara.itaru\}@image.iit.tsukuba.ac.jp}}

\begin{document}
\maketitle
\begin{strip}
\centering
\includegraphics[width=\textwidth]{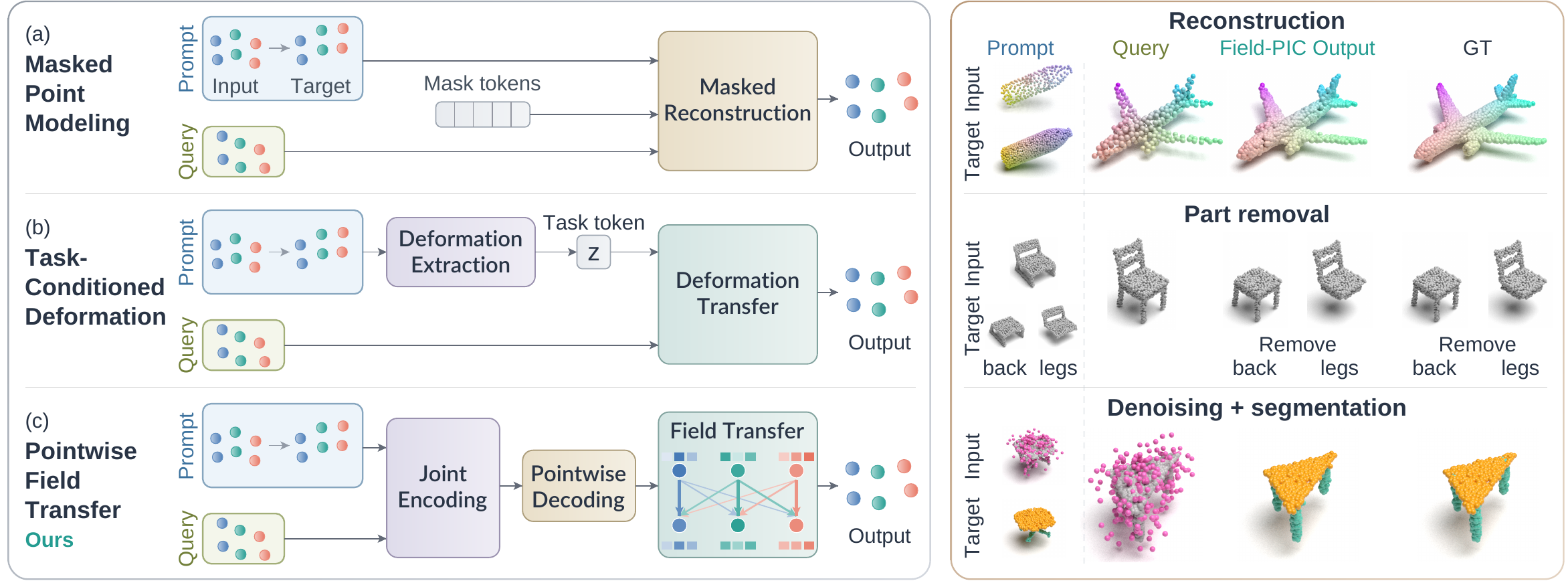}
\captionsetup{hypcap=false}
\captionof{figure}{\textbf{Pointwise field transfer for prompt-defined operations.}
Left: PIC~\cite{fang2023pic} predicts masked target patches (a), and DeformPIC~\cite{lin2026deformpic} conditions query processing on a prompt-derived task token (b).
Field-PIC learns pointwise correspondences that transfer field samples from the prompt to the query (c).
Right: a single Field-PIC model reconstructs a sparse query, follows two part-removal demonstrations and combines denoising with segmentation.
For part removal, the prompt and query inputs are fixed while the prompt target changes.
Pink marks input noise.}
\captionsetup{hypcap=true}
\label{fig:teaser}
\end{strip}

\begin{abstract}
Point cloud in-context learning enables a single model to perform multiple tasks from example prompts. However, strong performance on training tasks does not establish whether a model can follow prompts that specify new operations or task combinations. We address this challenge with Field-PIC, which explicitly represents the demonstrated operation as a field specifying each point's displacement, whether it is retained, and its label. Learned point-to-point correspondences transfer the field to the query, providing a common mechanism for geometric changes, point deletion, and labelling. Using this formulation, a single model performs prompt-defined part removal and merging and combines separately learned tasks, pairing segmentation with denoising or reconstruction. We introduce ShapeNet In-Context Rules to evaluate prompt-defined editing and task composition. On this benchmark, Field-PIC outperforms existing in-context models, including variants retrained on the training data used for Field-PIC. It also improves reconstruction, denoising, and registration over prior methods on ShapeNet In-Context and two out-of-domain benchmarks. Code, model weights, and the rule suite will be released.
\end{abstract}

\section{Introduction}
\label{sec:intro}

In-context learning (ICL) enables a model to perform a new task from a few input-output examples, without any parameter update \cite{brown2020gpt3,dong2022survey}. For 3D point clouds this idea was introduced by Point-In-Context (PIC) \cite{fang2023pic}, which casts reconstruction, denoising, registration and part segmentation as one problem: given a prompt pair and a query input, produce the query output as a point cloud. Subsequent work has improved the architecture and training objectives \cite{liu2026picpp,jiang2024dgpic,jiang2024pcotta,shao2025micas,lin2026deformpic,zhang2026promptpath}, leading to stronger performance on the ShapeNet In-Context benchmark.

Accuracy on the four benchmark tasks is, however, only part of what in-context learning promises. The prompt should define the operation to perform, including operations absent from training and combinations of separately learned operations. Existing approaches \cite{fang2023pic,lin2026deformpic} primarily use prompts as contextual cues for task inference, a form of implicit task conditioning discussed in PromptPath \cite{zhang2026promptpath}. This reliance on learned task behaviours limits their ability to follow prompt-defined editing rules and combine separately learned operations (\cref{sec:rules}).

To address this challenge, we introduce Field-PIC, which represents the demonstrated operation as a field of displacement, existence and attributes defined at individual points. The prompt pair supplies field samples, and learned point-to-point correspondences transfer their values to the query (\cref{fig:teaser}c). Within a single model trained once, this unified representation supports geometric changes and point labelling at the same query points, allowing the demonstrated operations to be combined. For example, changing the prompt target changes which part is removed from a fixed query, while a joint denoising--segmentation prompt specifies both the retained points and their part labels (\cref{fig:teaser}, right).

To encourage the predicted attributes to follow the prompt's label assignment, we train Field-PIC on ShapeNet In-Context with additional random-code labelling episodes. These episodes use the same source datasets and training splits as ShapeNet In-Context: ShapeNetPart \cite{yi2016shapenetpart} and ShapeNet-55 \cite{chang2015shapenet}. A part can receive different codes across episodes, so its geometry alone does not determine the required code.

To evaluate prompt-defined editing and task composition, we introduce ShapeNet In-Context Rules, a frozen suite covering prompt-defined part removal, region cropping, part merging, joint denoising and segmentation, and joint reconstruction and segmentation. Field-PIC outperforms existing in-context models overall, including PIC-Cat and DeformPIC retrained with the same random-code labelling episodes. Additional random-code supervision improves PIC-Cat on part removal and merging, while Field-PIC maintains an advantage across all five rule tasks (\cref{sec:rules}).

On ShapeNet In-Context, Field-PIC substantially improves reconstruction and denoising over prior in-context models and outperforms PIC and DeformPIC in per-point segmentation. It also achieves the best results on all three geometric tasks in the out-of-domain ModelNet40 \cite{wu2015modelnet} and ScanObjectNN \cite{uy2019scanobjectnn} In-Context benchmarks.

Our contributions are summarised as follows.
\begin{itemize}
\item We formulate point cloud in-context learning as field transfer. A unified representation of displacement, existence and attributes enables a single model trained once to perform prompt-defined part editing and combine segmentation with denoising or reconstruction through learned point-to-point correspondences.
\item We introduce ShapeNet In-Context Rules, an evaluation suite for following prompt-defined editing rules and combining separately learned operations. It tests whether prompts specify the operation to perform, beyond identifying a benchmark task.
\item We achieve state-of-the-art results on the geometric tasks of ShapeNet In-Context and the out-of-domain ModelNet40 and ScanObjectNN benchmarks, and substantially improve per-point segmentation over PIC and DeformPIC. On ShapeNet In-Context Rules, Field-PIC achieves the strongest overall results, with substantial gains in region cropping and joint denoising and segmentation over baselines retrained on the same training data.
\end{itemize}

\section{Related Work}
\label{sec:related}

\paragraph{Point cloud in-context learning.}
PIC \cite{fang2023pic} predicts masked target patches from prompt and query patches (\cref{fig:teaser}a), extending masked point modelling \cite{yu2022pointbert,pang2022pointmae,zhang2022pointm2ae} to in-context learning. Part labels are represented as fixed 3D label points. DeformPIC \cite{lin2026deformpic} extracts a task token from the prompt pair and uses it to condition target-coordinate prediction from the query (\cref{fig:teaser}b). For segmentation, PIC++ \cite{liu2026picpp} randomises label-point assignments to encourage prompt-dependent label prediction. MICAS \cite{shao2025micas} adapts point sampling to the task and prompt selection to the query.

Generalisation has also been studied across domains and tasks. DG-PIC \cite{jiang2024dgpic}, PCoTTA \cite{jiang2024pcotta} and SADG \cite{jiang2026sadg} address domain shift. PromptPath \cite{zhang2026promptpath} uses prompt-driven routing to compose low-rank experts and reports cross-task generalisation to held-out part segmentation. Our evaluation examines prompt-defined editing and combinations of segmentation with denoising or reconstruction, testing whether models can follow demonstrated rules and combine operations learned separately.

\paragraph{Per-point fields in 3D perception.}
Per-point prediction is widely used in task-specific 3D networks \cite{qi2017pointnet,qi2017pointnet2,wang2019dgcnn,zhao2021pointtransformer,hu2020randlanet,wu2024pointtransformer3}. VoteNet \cite{qi2019votenet} and PointGroup \cite{jiang2020pointgroup} predict offsets toward object or instance centres. PointCleanNet \cite{rakotosaona2020pointcleannet} first classifies outliers and then predicts corrections for the remaining points.

Related geometric methods model transformations and dense deformations between shapes. Registration methods recover rigid transformations from learned correspondences \cite{wang2019dcp,huang2021predator,qin2022geotransformer} or model non-rigid motion through hierarchical deformation fields \cite{li2022ndp}. Dense deformations are learned as scene flow \cite{liu2019flownet3d,wu2020pointpwc}, through templates \cite{groueix2018coded}, flows \cite{jiang2020shapeflow} or shape priors \cite{tang2022nsdp}. Field-PIC represents the demonstrated operation as a unified pointwise field and transfers field samples from the prompt to the query through learned correspondences.

\paragraph{Prompt conditioning in in-context learning.}
Visual Prompting \cite{bar2022visualprompting} and Painter \cite{wang2023painter} formulate visual tasks as image inpainting, while Prompt Diffusion \cite{wang2023promptdiffusion} conditions a diffusion model on example pairs. For segmentation, SegGPT \cite{wang2023seggpt} randomises segment colours to encourage predictions to follow the colour assignment demonstrated by the prompt. Studies of language models examine both latent task representations derived from demonstrations \cite{hendel2023taskvectors,liu2024icv} and the ability to follow example-defined label relationships \cite{kossen2023incontext}. In point clouds, we test whether predictions follow the demonstrated rule by keeping the query and prompt input fixed while changing the prompt target.

\section{Method}
\label{sec:method}

\begin{figure*}[t]
\centering
\includegraphics[width=\textwidth]{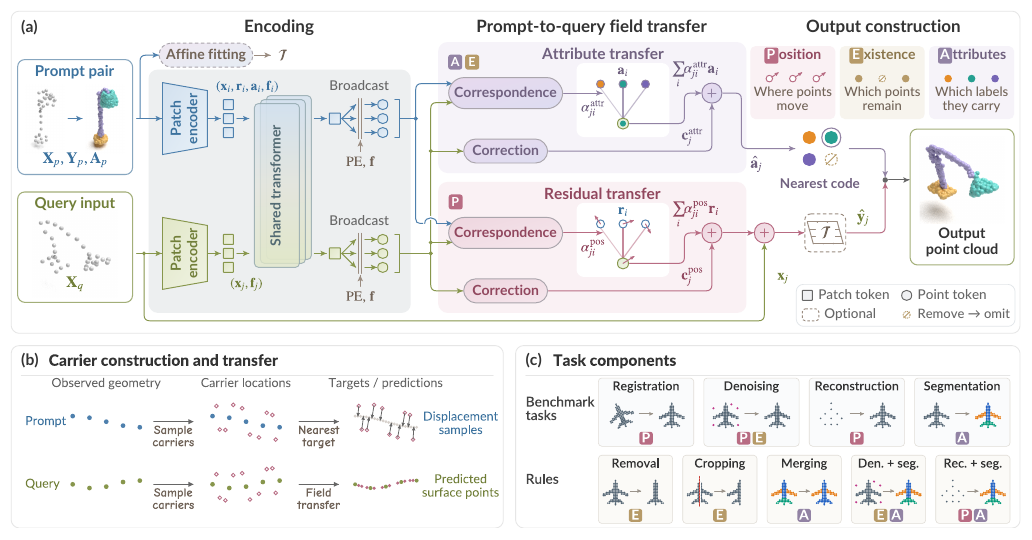}
\caption{\textbf{Overview of Field-PIC.}
(a) A prompt pair demonstrates joint reconstruction and segmentation.
Patch encoders and a shared transformer produce patch tokens, which are
broadcast to points and combined with positional encodings and local geometric
features. Separate correspondences transfer prompt residuals and attribute
codes, with learned corrections refining both predictions. An optional affine
transform $\T$ fitted to prompt geometry maps corrected positions to the output
frame. Nearest-code matching determines labels and retention. These outputs
specify positions (P), existence (E) and attributes (A).
(b) Prompt carriers obtain displacement samples from dense targets. The
predicted field displaces query carriers to reconstructed surface points.
(c) Field components used for benchmark tasks and prompt-defined rules.}
\label{fig:method}
\end{figure*}

Field-PIC infers an operation from a prompt input--output pair and applies it to a query point cloud. We represent the operation by pointwise field values and predict the query field through learned correspondences to the prompt (\cref{fig:method}(a)).

\subsection{Task representation}
\label{sec:field}

For a point cloud $X$, we represent the task by a field
\begin{equation}
F_X(\x)=\big(\dd_X(\x),e_X(\x),\aaa_X(\x)\big),
\label{eq:task_field}
\end{equation}
where $\dd_X(\x)\in\R^3$ moves a point to $\x+\dd_X(\x)$, the existence indicator $e_X(\x)\in\{0,1\}$ determines whether it appears in the output, and $\aaa_X(\x)\in\R^3$ encodes its label. These components represent geometric changes, point retention and labelling within a unified field (\cref{fig:method}(c)).

We express the prompt as input positions $\Xp=\{\x_i\}_{i=1}^{N}$, geometric targets $\Yp=\{\y_i\}_{i=1}^{N}$ and attribute codes $\Ap=\{\aaa_i\}_{i=1}^{N}$. Each target $\y_i$ and code $\aaa_i$ is associated with prompt point $\x_i$, giving displacement samples $\dd_{\Xp}(\x_i)=\y_i-\x_i$ and attribute samples $\aaa_i$. Task-specific conversions are detailed in \cref{sec:s_data}.

Given query input $\Xq=\{\x_j\}_{j=1}^{M}$, our goal is to infer its field values from these prompt samples. When additional output points are needed, we also evaluate the field at generated \emph{carrier} locations around the observed input (\cref{sec:carriers}).

\subsection{Prompt-to-query field transfer}
\label{sec:transfer}

At each query point, field transfer combines prompt samples using learned correspondence weights. For geometry, we transfer local displacement residuals after separating a global transform. For attributes, we transfer the prompt codes. The network learns separate correspondences for these two quantities and predicts additive corrections to the transferred values (\cref{fig:method}(a)).

\paragraph{Global motion and residual geometry.}
To separate global motion from local changes, we optionally fit an affine transform $\T(\x)=\mathbf{B}\x+\mathbf{t}$ to the observed prompt pairs $(\x_i,\y_i)$ by iteratively reweighted least squares \cite{holland1977irls}. If omitted, $\T$ is the identity. We express the remaining geometric change in the input coordinate frame,
\begin{equation}
\mathbf{r}_i=\mathbf{B}^{\dagger}(\y_i-\mathbf{t})-\x_i,
\label{eq:residual}
\end{equation}
where $\mathbf{B}^{\dagger}$ is the Moore--Penrose pseudoinverse. Generated carriers are excluded from the affine fit. The residuals $\mathbf{r}_i$ provide the geometric samples for transfer.

\paragraph{Learning pointwise correspondences.}
To relate these samples to the query, we jointly encode the prompt and query. The prompt encoder takes positions $\x_i$, residuals $\mathbf{r}_i$, attribute codes $\aaa_i$ and local geometric features $\mathbf{f}_i$ (defined in \cref{sec:s_arch}). The query encoder takes positions $\x_j$ and local geometric features $\mathbf{f}_j$. PointNet-style encoders aggregate the pointwise inputs within each patch into a token \cite{qi2017pointnet,yu2022pointbert}. A shared transformer processes prompt and query tokens jointly \cite{vaswani2017attention}. Each transformed patch token is broadcast to the points in its patch and concatenated with their positional encodings and local geometric features. The resulting pointwise features feed the correspondence heads, while query features also feed the correction heads.

Geometric similarity and label agreement need not favour the same prompt points. We therefore use separate correspondence features $\mathbf{k}^s_i,\mathbf{q}^s_j\in\R^D$ for $s\in\{\mathrm{pos},\mathrm{attr}\}$. The weight assigned to prompt sample $i$ at query point $j$ is
\begin{equation}
\alpha^s_{ji}=\operatorname{softmax}_i\!\left(
-\beta\|\x_j-\x_i\|^2+
\frac{(\mathbf{q}^s_j)^\top\mathbf{k}^s_i}{\sqrt{D}}
\right),
\label{eq:attn}
\end{equation}
where $\beta>0$ is a learned spatial scale and the softmax normalises the weights over prompt samples.

\paragraph{Transferring field samples.}
The geometric weights combine prompt residuals at each query point, while the attribute weights combine prompt codes. Adding learned corrections gives
\begin{align}
\hat{\y}_j &= \T\!\left(\x_j+\sum_i\alpha^{\mathrm{pos}}_{ji}\mathbf{r}_i+\mathbf{c}^{\mathrm{pos}}_j\right),
\label{eq:pos}\\
\hat{\aaa}_j &= \sum_i\alpha^{\mathrm{attr}}_{ji}\aaa_i+\mathbf{c}^{\mathrm{attr}}_j.
\label{eq:attr}
\end{align}
Here, $\mathbf{c}^{\mathrm{pos}}_j$ and $\mathbf{c}^{\mathrm{attr}}_j$ are learned corrections to the transferred geometric residual and attribute code, respectively. The position prediction defines the query displacement $\hat{\y}_j-\x_j$. The attribute prediction also determines point retention (\cref{sec:gated}).

The query-feature and correction output layers are zero-initialised. The initial transfer therefore uses a soft spatial kernel, with geometric residuals applied before the affine transform. Architecture and patch-to-point assembly details are provided in \cref{sec:s_arch}.

\subsection{Output construction}
\label{sec:gated}
\label{sec:carriers}

\paragraph{Point retention and labelling.}
Predicted attributes are decoded to discrete labels by nearest-code matching (\cref{fig:method}(a)). A point assigned the episode's designated remove code has existence zero and is omitted from the output. When the prompt contains this code, geometry and attributes are inferred from the retained prompt and query points.

\paragraph{Reconstruction with carriers.}
When additional output points are needed, we sample carrier locations around observed points in both the prompt and query by adding Gaussian noise (\cref{fig:method}(b)). Each prompt carrier is assigned its nearest point in the dense prompt target as a geometric target, while observed prompt points map to themselves. The query carriers are processed by the same field-transfer model, which predicts their positions on the reconstructed surface. In fixed-size denoising, carriers around the retained points restore the required output point count. For joint reconstruction and segmentation, the model also predicts attributes at the carrier locations, assigning part labels to the reconstructed points.

\subsection{Training}
\label{sec:training}

We use the ShapeNet In-Context training data \cite{fang2023pic}, converted to the representation in \cref{sec:field}. We augment this training with random-code labelling episodes from the same source datasets and training splits. Varying the codes across episodes encourages attribute predictions to follow the prompt's label assignment, as in the random-label training of PIC++ \cite{liu2026picpp}. These episodes label object parts, spatial regions separated by a plane or partitioned into bands, or perturbed and unperturbed points. Prompt and query share the label assignment within each episode. Each training episode contains a single task. For this augmentation, each benchmark batch is replaced with probability 0.25 by a random-code labelling batch.

We supervise observed-point positions (\cref{eq:pos}) with a smooth L1 loss $\mathcal{L}_{\mathrm{pos}}$ and labelled attributes (\cref{eq:attr}) with a Euclidean-distance loss $\mathcal{L}_{\mathrm{attr}}$. For query points whose target label occurs in the prompt, $\mathcal{L}_{\mathrm{corr}}$ is the negative log of the total attribute-attention weight (\cref{eq:attn}) assigned to prompt points with that label. Reconstruction additionally uses a Chamfer loss $\mathcal{L}_{\mathrm{CD}}$ between the predicted point set, including carriers, and the dense query target. The full objective and loss definitions are provided in \cref{sec:s_arch}.

We train with AdamW \cite{loshchilov2019adamw}, a peak learning rate of $2\times10^{-4}$, a cosine schedule and batch size 128, for 300 epochs in total.

\section{Experiments}
\label{sec:experiments}

\subsection{Setup}
\label{sec:setup}

\paragraph{Benchmarks.}
ShapeNet In-Context \cite{fang2023pic} comprises four tasks built from ShapeNet-55 \cite{chang2015shapenet} and ShapeNetPart \cite{yi2016shapenetpart}, with 174,404 training and 43,050 test pairs. Reconstruction, denoising and registration each have five difficulty levels and are evaluated by $\ell_2$ Chamfer distance \cite{fan2017psgn}, reported as CD$\times10^3$ following prior work \cite{fang2023pic,lin2026deformpic}. Following DeformPIC's evaluation and prompt-selection protocols \cite{lin2026deformpic}, we evaluate the same geometric tasks without adaptation on the out-of-domain ModelNet40 \cite{wu2015modelnet} and ScanObjectNN \cite{uy2019scanobjectnn} In-Context benchmarks that it introduced.

\paragraph{Part segmentation protocols.}
\label{sec:segprotocol}
We report segmentation mIoU under the ShapeNet In-Context patch-level protocol \cite{fang2023pic} and a per-point protocol. The former constructs target patches in label space, while the latter uses ground-truth labels of sampled query input points. Both use the same predicted attributes from Field-PIC: patch-level scoring assigns the centre's label throughout each patch, whereas per-point scoring uses each point's own label. Target construction and scoring details are provided in \cref{sec:s_protocol}.

\paragraph{ShapeNet In-Context Rules.}
ShapeNet In-Context Rules evaluates the use of learned part and spatial partitions for point retention, prompt-defined grouping of parts, and combinations of separately trained tasks. The suite uses the same source datasets and train/test splits as ShapeNet In-Context. Each episode pairs a training-split prompt with a test-split query, using the same operation parameters for both. Each task has 2000 fixed evaluation episodes.

\emph{Part removal} deletes one part chosen per episode. \emph{Region cropping} removes the points on one side of a plane specified by the prompt, testing the transfer of spatial partitions from labelling to point removal. \emph{Part merging} assigns a shared random code to the parts in each merged group. \emph{Joint denoising and segmentation} uses the clipped Gaussian noise distribution of ShapeNet In-Context to perturb a subset of existing points at five noise levels. Perturbed points are marked for removal, while unperturbed points receive per-episode part codes. \emph{Joint reconstruction and segmentation} reconstructs a sparse query and assigns part labels to the reconstructed points using the same demonstration.

Part removal and region cropping are evaluated by deletion F1, and part merging by label accuracy and mIoU. Joint denoising and segmentation reports deletion F1, label accuracy and mIoU. Its label metrics are evaluated on points that should be retained, with incorrect removals counted as errors. Joint reconstruction and segmentation reports CD, label accuracy and mIoU on the complete query target. Task-specific sampling and scoring details are provided in \cref{sec:s_rules}.

\paragraph{Baselines.}
We compare with published results for point-cloud in-context learning and evaluate the public checkpoints of PIC-Cat, PIC-Sep and DeformPIC using their released code. We also retrain these models on the training data used for Field-PIC. Each benchmark training batch is replaced with probability 0.25 by a batch from the same random-code labelling generators. We retain each model's released training configuration and 300-epoch schedule, and denote the retrained variants by +RC. PIC-Sep + RC did not converge under this training configuration and is omitted from the reported comparisons.

For label prediction in rule tasks, PIC and DeformPIC, including their +RC variants, receive prompt targets whose 3D coordinates encode the rule labels, following their segmentation representation. Their predicted coordinates are decoded by nearest-code matching in label space. For joint tasks, these baselines first remove noise or reconstruct the query, then segment the resulting points using the same demonstration. Prompt representations and computational costs are detailed in \cref{sec:s_baselines,sec:s_compute}, respectively.

\subsection{ShapeNet In-Context}
\label{sec:indomain}

\begin{figure*}[!t]
\centering
\includegraphics[width=0.92\linewidth]{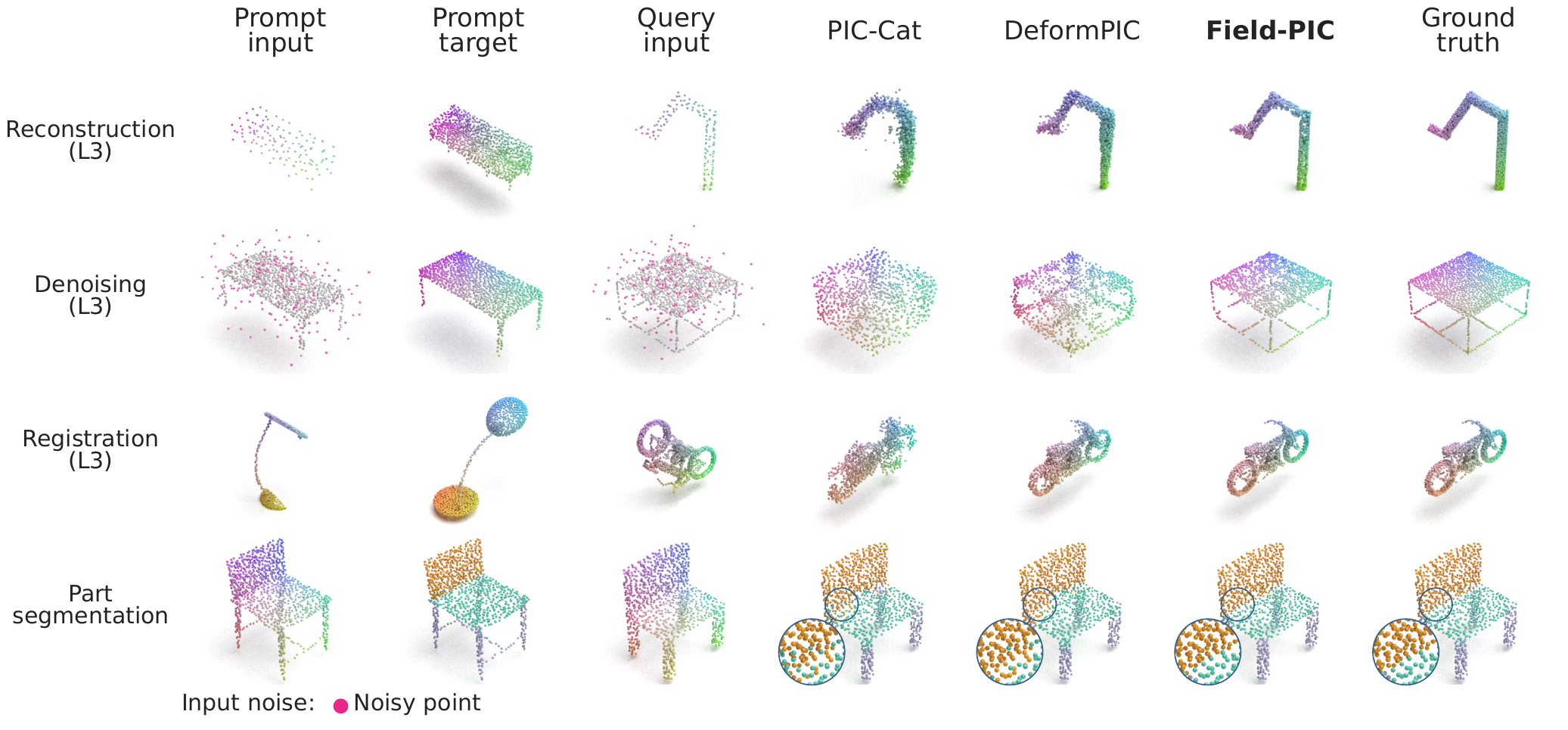}
\caption{\textbf{ShapeNet In-Context}, one episode per task. Reconstruction, denoising and registration are shown at difficulty level 3. Insets magnify the circled regions in the segmentation row by 2$\times$. Pink marks noise in the denoising inputs. \Cref{sec:s_qual} provides more examples across tasks and difficulty levels.}
\label{fig:benchmark}
\end{figure*}

\begin{table*}[t]
\caption{\textbf{ShapeNet In-Context.} Geometric tasks report CD ($\times10^{3}$) per difficulty level and averaged. Segmentation reports patch-level and per-point mIoU (\cref{sec:segprotocol}). Grey rows are task-specific references. Bold and underlined values mark the best and second-best in-context results. Methods marked $^{\dagger}$ score candidate prompts for each query and select the highest-scoring one instead of sampling randomly. $^{*}$Original reports do not explicitly distinguish the two segmentation protocols, so their scores are listed in the point column for reference. Per-point results are marked \ph{} where required checkpoints or code were not publicly available.}
\label{tab:indomain}
\centering
\scriptsize
\setlength{\tabcolsep}{2pt}
\begin{tabular}{llcccccc|cccccc|cccccc|cc}
\toprule
& & \multicolumn{6}{c|}{Reconstruction $\downarrow$} & \multicolumn{6}{c|}{Denoising $\downarrow$} & \multicolumn{6}{c|}{Registration $\downarrow$} & \multicolumn{2}{c}{Seg. mIoU $\uparrow$} \\
Method & Venue & L1 & L2 & L3 & L4 & L5 & avg & L1 & L2 & L3 & L4 & L5 & avg & L1 & L2 & L3 & L4 & L5 & avg & patch & point \\
\midrule
\rowcolor{gray!20}
\multicolumn{22}{c}{\textit{Task-specific: one model per task}} \\
\cmidrule(lr){1-22}
\rowcolor{gray!20}
PCT \cite{guo2021pct} & CVM'21 & 2.4 & 2.4 & 2.5 & 2.6 & 3.0 & 2.6 & 2.3 & 2.2 & 2.2 & 2.2 & 2.3 & 2.2 & 5.3 & 5.7 & 6.3 & 6.9 & 7.2 & 6.3 & \ph & 79.5$^{*}$ \\
\rowcolor{gray!20}
ACT \cite{dong2023act} & ICLR'23 & 2.4 & 2.5 & 2.3 & 2.5 & 2.8 & 2.5 & 2.2 & 2.3 & 2.2 & 2.3 & 2.5 & 2.3 & 5.1 & 5.6 & 5.9 & 6.0 & 7.0 & 5.9 & \ph & 81.2$^{*}$ \\
\midrule
\multicolumn{22}{c}{\textit{In-context: one model for all tasks}} \\
\cmidrule(lr){1-22}
PIC-Cat \cite{fang2023pic} & NeurIPS'23 & 3.2 & 3.6 & 4.6 & 4.9 & 5.5 & 4.3 & 3.9 & 4.6 & 5.3 & 6.0 & 6.8 & 5.3 & 10.0 & 11.4 & 13.8 & 16.9 & 18.6 & 14.1 & 79.0 & 70.2 \\
PIC-Sep \cite{fang2023pic} & NeurIPS'23 & 4.7 & 4.3 & 4.3 & 4.4 & 5.7 & 4.7 & 6.3 & 7.2 & 7.9 & 8.2 & 8.6 & 7.6 & 8.6 & 9.2 & 10.2 & 11.3 & 12.4 & 10.3 & 75.0 & 69.0 \\
PIC++-Cat \cite{liu2026picpp} & IJCV'26 & 4.5 & 3.3 & 3.7 & 4.6 & 5.4 & 4.3 & 3.8 & 4.3 & 5.1 & 5.6 & 6.7 & 5.1 & 9.7 & 11.6 & 12.8 & 15.9 & 18.0 & 13.6 & 85.3 & \ph \\
PIC++-Sep \cite{liu2026picpp} & IJCV'26 & 4.5 & 4.1 & 4.2 & 4.2 & 5.9 & 4.6 & 5.8 & 7.1 & 7.7 & 8.2 & 8.4 & 7.4 & 7.6 & 6.2 & 6.8 & 6.9 & 7.9 & 7.1 & 85.5 & \ph \\
PIC-Cat + MICAS$^{\dagger}$ \cite{shao2025micas} & CVPR'25 & 4.6 & 4.2 & 4.5 & 4.8 & 5.7 & 4.7 & 4.2 & 4.4 & 4.6 & 4.9 & 5.1 & 4.6 & 5.7 & 6.5 & 9.1 & 12.5 & 15.4 & 9.8 & 87.9 & \ph \\
PIC-Sep + MICAS$^{\dagger}$ \cite{shao2025micas} & CVPR'25 & 3.8 & 3.9 & 4.0 & 4.4 & 5.6 & 4.3 & 4.4 & 4.9 & 5.2 & 5.5 & 5.7 & 5.1 & 3.4 & 3.6 & 3.7 & 3.8 & 4.0 & 3.7 & 86.8 & \ph \\
PromptPath-Cat$^{\dagger}$ \cite{zhang2026promptpath} & arXiv'26 & 3.4 & 4.6 & 4.5 & 4.6 & 5.1 & 4.4 & 3.7 & 3.9 & 4.1 & 4.4 & 4.6 & 4.1 & 4.3 & 5.1 & 6.8 & 9.6 & 13.3 & 7.8 & \textbf{89.9} & \ph \\
PromptPath-Sep$^{\dagger}$ \cite{zhang2026promptpath} & arXiv'26 & 2.6 & 2.8 & 3.2 & 3.6 & 4.6 & 3.4 & 2.9 & \underline{3.2} & \underline{3.4} & \underline{3.6} & \underline{3.7} & \underline{3.3} & 2.5 & 2.7 & 2.7 & 2.8 & 2.9 & 2.7 & \underline{89.5} & \ph \\
DeformPIC \cite{lin2026deformpic} & CVPR'26 & \underline{2.2} & \underline{2.3} & \underline{2.5} & \underline{2.8} & \underline{3.9} & \underline{2.7} & \underline{2.8} & 3.3 & 3.6 & 3.8 & 3.9 & 3.5 & \underline{1.9} & \underline{1.9} & \underline{1.9} & \underline{2.0} & \underline{2.1} & \underline{2.0} & 83.9 & 73.4 \\
\midrule
\multicolumn{22}{c}{\textit{In-context, retrained with random-code labelling (\cref{sec:training})}} \\
\cmidrule(lr){1-22}
PIC-Cat + RC &  & 3.63 & 3.81 & 4.21 & 4.60 & 6.73 & 4.60 & 4.07 & 4.73 & 5.12 & 5.51 & 5.87 & 5.06 & 8.86 & 12.26 & 16.07 & 19.24 & 20.81 & 15.45 & 80.4 & 70.6 \\
DeformPIC + RC &  & 2.34 & 2.51 & 2.76 & 3.10 & 4.21 & 2.98 & 3.08 & 3.62 & 3.91 & 4.15 & 4.27 & 3.81 & 2.31 & 2.40 & 2.46 & 2.55 & 2.76 & 2.50 & 83.9 & \underline{73.5} \\
\midrule
\textbf{\ours} &  & \textbf{1.29} & \textbf{1.74} & \textbf{2.07} & \textbf{2.44} & \textbf{3.05} & \textbf{2.12} & \textbf{0.35} & \textbf{0.69} & \textbf{0.98} & \textbf{1.26} & \textbf{1.46} & \textbf{0.95} & \textbf{0.019} & \textbf{0.020} & \textbf{0.020} & \textbf{0.020} & \textbf{0.021} & \textbf{0.020} & 85.7 & \textbf{82.8} \\
\bottomrule
\end{tabular}
\end{table*}

\Cref{tab:indomain} reports the in-domain results, with further comparisons against task-specific and multitask methods \cite{qi2017pointnet,wang2019dgcnn,guo2021pct,dong2023act,pang2022pointmae,zhang2023i2pmae,qi2023recon,zhang2024pcpmae} in \cref{tab:s_indomain_full}. Field-PIC achieves the lowest average CD among in-context methods on all three geometric tasks. Relative to the strongest prior in-context result for each task, CD decreases from 2.7 to 2.12 for reconstruction, from 3.3 to 0.95 for denoising, and from 2.0 to 0.020 for registration.

For part segmentation, Field-PIC achieves a per-point mIoU of 82.8, compared with 73.4 for DeformPIC, 70.2 for PIC-Cat and 69.0 for PIC-Sep using their public checkpoints. Under the patch-level protocol, it achieves 85.7 mIoU, above DeformPIC (83.9) and close to PIC++-Cat (85.3) and PIC++-Sep (85.5).

Field-PIC also outperforms PIC-Cat + RC and DeformPIC + RC on all three geometric tasks and per-point segmentation. Relative to its public checkpoint, PIC-Cat + RC slightly improves denoising CD and per-point mIoU (70.2 to 70.6), while its reconstruction and registration CD increase. DeformPIC + RC has higher CD on all three geometric tasks than its public checkpoint, while its segmentation mIoU remains similar.

\subsection{Out-of-domain benchmarks}
\label{sec:ood}

\begin{figure*}[!t]
\centering
\includegraphics[width=0.92\linewidth]{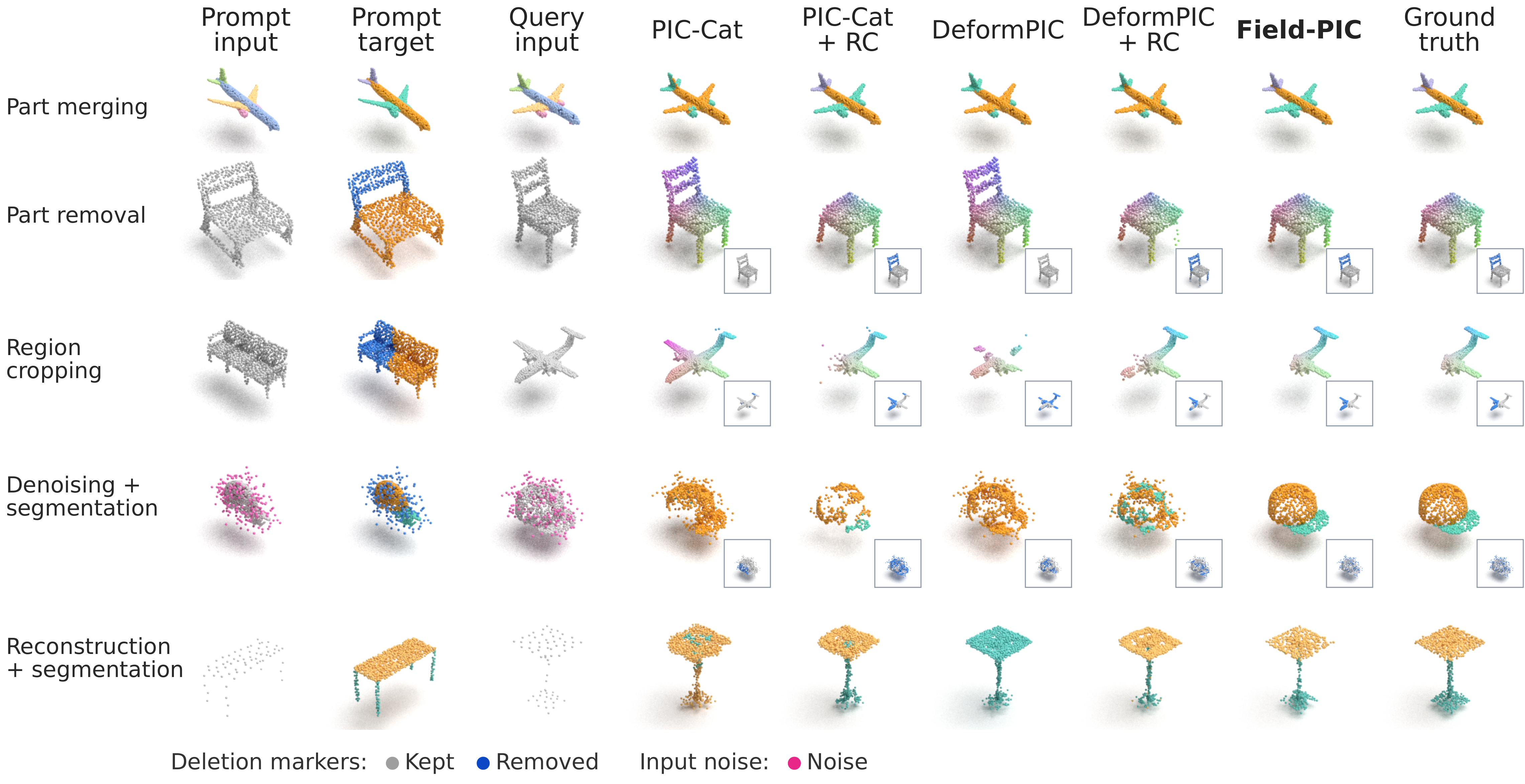}
\caption{\textbf{ShapeNet In-Context Rules}, one episode per task. Part-merging colours denote original parts in inputs and merged groups in targets. For part removal, region cropping and joint denoising and segmentation, baseline panels show query inputs filtered by decoded labels, whereas Field-PIC shows predicted retained-point positions. Insets show the full query: retained points are grey and removed points blue, using predicted decisions for models and true decisions for ground truth. Blue also denotes removal in prompt targets. Pink denotes input noise. Joint-task outputs are coloured by part label, with reconstructed points shown for reconstruction and segmentation.}
\label{fig:rules}
\end{figure*}

\begin{table}[t]
\caption{\textbf{Out-of-domain benchmarks} introduced by DeformPIC \cite{lin2026deformpic} (\cd, five-level average). All methods use prompts constructed from clean target point clouds. Baselines are evaluated using their public checkpoints. No model is trained on either dataset. Per-level results are in \cref{tab:s_levels_ood}.}
\label{tab:ood}
\centering
\scriptsize
\setlength{\tabcolsep}{3pt}
\begin{tabular}{lcccccc}
\toprule
& \multicolumn{3}{c}{ScanObjectNN} & \multicolumn{3}{c}{ModelNet40} \\
\cmidrule(lr){2-4}\cmidrule(lr){5-7}
Method & Rec. & Den. & Reg. & Rec. & Den. & Reg. \\
\midrule
PIC-Cat \cite{fang2023pic} & 7.34 & 9.05 & 19.50 & 5.98 & 6.71 & 14.97 \\
PIC-Sep \cite{fang2023pic} & 5.33 & 8.96 & 8.18 & 5.43 & 8.88 & 7.56 \\
DeformPIC \cite{lin2026deformpic} & 4.01 & 5.10 & 1.97 & 3.34 & 4.00 & 2.21 \\
\textbf{\ours} & \textbf{2.49} & \textbf{1.02} & \textbf{0.017} & \textbf{2.51} & \textbf{1.12} & \textbf{0.020} \\
\bottomrule
\end{tabular}
\end{table}

On ScanObjectNN In-Context and ModelNet40 In-Context, Field-PIC achieves the lowest CD among the compared methods for reconstruction, denoising and registration (\cref{tab:ood}). Relative to DeformPIC, reconstruction CD is 25--38\% lower and denoising CD is 72--80\% lower across the two datasets. Field-PIC also achieves the lowest CD at every difficulty level for each task (\cref{tab:s_levels_ood}).

\subsection{Prompt-defined rules and task composition}
\label{sec:rules}

\begin{table*}[!t]
\caption{\textbf{ShapeNet In-Context Rules.} Each task uses 2,000 episodes. Denoising + segmentation and reconstruction + segmentation share prompt--query pairs and part codes. Scores are averaged over five noise or sparsity levels. Per-level results are provided in \cref{sec:s_composition_levels}. Part merging reports mIoU over the merged groups. Best and second-best model results are bold and underlined.}
\label{tab:rules}
\centering
\scriptsize
\setlength{\tabcolsep}{2.5pt}
\renewcommand{\arraystretch}{0.96}
\begin{tabular}{@{}lw{c}{34pt}|w{c}{34pt}|*{2}{w{c}{34pt}}|*{3}{w{c}{34pt}}|*{3}{w{c}{34pt}}@{}}
\toprule
& Part removal & Region crop & \multicolumn{2}{c|}{Part merge} & \multicolumn{3}{c|}{Denoising + segmentation} & \multicolumn{3}{c}{Reconstruction + segmentation} \\
Method & F1 $\uparrow$ & F1 $\uparrow$ & acc. $\uparrow$ & mIoU $\uparrow$ & F1 $\uparrow$ & acc. $\uparrow$ & mIoU $\uparrow$ & CD$\times10^3$ $\downarrow$ & acc. $\uparrow$ & mIoU $\uparrow$ \\
\midrule
\multicolumn{11}{c}{\textit{In-context, public checkpoints}} \\
\cmidrule(lr){1-11}
PIC-Cat & 30.6 & 41.6 & 55.3 & 31.8 & 34.5 & 16.7 & 9.9 & 5.96 & 41.7 & 19.8 \\
PIC-Sep & 31.5 & 41.1 & 53.4 & 30.8 & 29.9 & 18.4 & 9.4 & 4.47 & 40.0 & 19.5 \\
DeformPIC & 25.8 & 39.3 & 57.8 & 31.6 & 36.3 & 12.4 & 6.0 & \underline{2.96} & 44.5 & 19.5 \\
\midrule
\multicolumn{11}{c}{\textit{In-context, retrained with random-code labelling (\cref{sec:training})}} \\
\cmidrule(lr){1-11}
PIC-Cat + RC & \underline{80.3} & \underline{81.6} & \underline{87.5} & \underline{75.1} & \underline{47.0} & \underline{22.2} & \underline{17.2} & 5.40 & \underline{79.9} & \underline{60.9} \\
DeformPIC + RC & 47.0 & 66.2 & 68.9 & 49.1 & 44.7 & 15.3 & 10.7 & 3.29 & 66.6 & 46.1 \\
\midrule
\textbf{\ours} & \textbf{88.3} & \textbf{97.1} & \textbf{92.9} & \textbf{84.7} & \textbf{81.5} & \textbf{84.7} & \textbf{75.0} & \textbf{2.25} & \textbf{89.6} & \textbf{77.0} \\
\bottomrule
\end{tabular}
\end{table*}

\begin{table}[t]
\caption{\textbf{Ablations.} RC and corr. denote random-code labelling and learned corrections. D+S and R+S combine segmentation with denoising and reconstruction, respectively. Metrics follow \cref{tab:indomain,tab:rules}. Shading marks CD increases of at least 5\% or F1/mIoU drops of at least 2 points relative to Full.}
\label{tab:ablation}
\centering
\footnotesize
\setlength{\tabcolsep}{1pt}
\renewcommand{\arraystretch}{1.15}
\begin{tabular*}{\columnwidth}{@{\extracolsep{\fill}}lccccccccc@{}}
\toprule
\multirow{3}{*}{Variant} & \multicolumn{4}{c}{Benchmark} & \multicolumn{5}{c}{Rules} \\
\cmidrule(lr){2-5}\cmidrule(lr){6-10}
& Rec. & Den. & Reg. & Seg. & Rem. & Crop & Merge & D+S & R+S \\
& CD$\downarrow$ & CD$\downarrow$ & CD$\downarrow$ & mIoU$\uparrow$ & F1$\uparrow$ & F1$\uparrow$ & mIoU$\uparrow$ & mIoU$\uparrow$ & mIoU$\uparrow$ \\
\midrule
\textbf{Full} & 2.12 & 0.95 & 0.020 & 82.8 & 88.3 & 97.1 & 84.7 & 75.0 & 77.0 \\
\midrule
\textit{w/o} RC & 2.10 & 0.94 & 0.019 & 83.3 & \cellcolor[HTML]{FFC46B}41.9 & \cellcolor[HTML]{FFC46B}42.1 & \cellcolor[HTML]{FFC46B}39.9 & \cellcolor[HTML]{FFC46B}26.2 & \cellcolor[HTML]{FFC46B}27.3 \\
\addlinespace[2pt]
\textit{w/o} transfer & 2.14 & \cellcolor[HTML]{FFC46B}1.92 & 0.019 & \cellcolor[HTML]{FFC46B}80.0 & \cellcolor[HTML]{FFC46B}80.8 & \cellcolor[HTML]{FFC46B}92.0 & \cellcolor[HTML]{FFC46B}80.7 & \cellcolor[HTML]{FFC46B}70.1 & 76.3 \\
\addlinespace[2pt]
\textit{w/o} corr. & \cellcolor[HTML]{FFC46B}2.39 & \cellcolor[HTML]{FFC46B}1.02 & 0.020 & 83.0 & 87.7 & 97.5 & 84.3 & 75.7 & 78.0 \\
\addlinespace[2pt]
\textit{w/o} affine & 2.13 & 0.95 & \cellcolor[HTML]{FFC46B}0.147 & 82.8 & 87.3 & 97.3 & 84.1 & 75.0 & 77.2 \\
\bottomrule
\end{tabular*}
\end{table}

\Cref{tab:rules} shows that Field-PIC achieves the best results across all reported metrics. Relative to its public checkpoint, RC improves PIC-Cat's deletion F1 for part removal by 49.7 points and label accuracy for part merging by 32.2 points, although both remain below Field-PIC's. RC also improves DeformPIC on all three editing tasks, but it remains below Field-PIC. On region cropping, Field-PIC achieves a deletion F1 of 97.1, compared with 81.6 for PIC-Cat + RC and 66.2 for DeformPIC + RC.

We further test task composition by combining segmentation with either denoising or reconstruction, operations learned separately during training. For joint denoising and segmentation, Field-PIC achieves 81.5 deletion F1 and 75.0 mIoU, compared with 47.0 and 17.2 for PIC-Cat + RC and 44.7 and 10.7 for DeformPIC + RC.

For joint reconstruction and segmentation from sparse inputs, Field-PIC achieves a mean CD of 2.25 and mIoU of 77.0, compared with 5.40 and 60.9 for PIC-Cat + RC and 3.29 and 46.1 for DeformPIC + RC.

\subsection{Ablations}
\label{sec:ablation}

\Cref{tab:ablation} examines the effects of random-code labelling, prompt-to-query field transfer, learned corrections and the affine component. Without random-code labelling, performance on ShapeNet In-Context remains close to that of the full model. The difference is much larger on prompt-defined editing and task composition. Part-removal F1 drops from 88.3 to 41.9, region-cropping F1 from 97.1 to 42.1, and part-merging mIoU from 84.7 to 39.9. For the two joint tasks, mIoU decreases from 75.0 to 26.2 for denoising and segmentation and from 77.0 to 27.3 for reconstruction and segmentation. This contrast shows that strong performance on the benchmark tasks does not by itself imply the ability to follow prompt-defined rules or combine separately learned operations.

The variant without field transfer predicts geometry and attribute codes from pointwise features, with prompt information still available through the shared transformer. Denoising CD increases from 0.95 to 1.92, and per-point segmentation mIoU decreases from 82.8 to 80.0. Part-removal F1 falls from 88.3 to 80.8, region-cropping F1 from 97.1 to 92.0, and joint denoising and segmentation mIoU from 75.0 to 70.1. These results support the contribution of explicit field transfer to denoising, segmentation and following prompt-defined rules.

The variant without learned corrections removes both position and attribute corrections. Reconstruction CD increases from 2.12 to 2.39 and denoising CD from 0.95 to 1.02, while segmentation and rule-task scores remain close to those of the full model. These results indicate that the corrections primarily benefit geometric reconstruction and denoising.

Without the affine component, the global transform is fixed to the identity, so the field transfers full prompt displacements. Registration CD increases from 0.020 to 0.147, while the other task scores remain similar. Even without this component, its registration CD remains lower than that of every baseline in \cref{tab:indomain}.

\subsection{Qualitative results}
\label{sec:qualitative}

\Cref{fig:benchmark} shows examples from the ShapeNet In-Context benchmark. In reconstruction, Field-PIC recovers the faucet's thin spout from sparse inputs. In denoising, it preserves the table's outline and slender frame, which are less distinct in the baseline outputs. The segmentation close-ups show predictions that more closely match the ground-truth boundary between the chair back and seat. In registration, Field-PIC aligns the query with the demonstrated pose while preserving the query shape.

\Cref{fig:rules} illustrates prompt-defined rules and task composition. In the part-merging and part-removal examples, PIC-Cat + RC and Field-PIC both follow the demonstrated operation. The differences are more pronounced in region cropping and joint denoising and segmentation: Field-PIC more closely matches the target crop and combines noise removal with correct part labelling in the joint example. In joint reconstruction and segmentation, Field-PIC produces a more complete reconstruction and more accurate part labelling than the +RC baselines. \Cref{fig:s_joint,fig:s_joint_reconstruction} provide examples of both joint tasks at all five difficulty levels.

The part-removal example in \cref{fig:teaser} (right) and the paired demonstrations in \cref{fig:s_paired_prompts} hold the prompt and query inputs fixed while changing the prompt target. The resulting changes in editing or labelling illustrate how Field-PIC follows different demonstrated rules for the same inputs.

\section{Conclusion and Limitations}
\label{sec:conclusion}

Field-PIC represents the operation demonstrated by a prompt as a unified field of displacement, existence and attributes. Learned point-to-point correspondences transfer field samples to the query to construct the output point cloud. This enables a single model to perform prompt-defined part editing and combine segmentation with denoising or reconstruction.

Field-PIC improves performance on all three geometric tasks on in-domain and out-of-domain benchmarks, and outperforms PIC and DeformPIC in per-point segmentation. On ShapeNet In-Context Rules, it achieves the strongest overall results, including comparisons with baselines retrained on the same data.

Extending Field-PIC to a broader range of prompt-defined geometric transformations is a direction for future work.

{
    \small
    \bibliographystyle{ieeenat_fullname}
    \bibliography{main}

\begin{thebibliography}{53}
\providecommand{\natexlab}[1]{#1}
\providecommand{\url}[1]{\texttt{#1}}
\expandafter\ifx\csname urlstyle\endcsname\relax
  \providecommand{\doi}[1]{doi: #1}\else
  \providecommand{\doi}{doi: \begingroup \urlstyle{rm}\Url}\fi

\bibitem[Bar et~al.(2022)Bar, Gandelsman, Darrell, Globerson, and
  Efros]{bar2022visualprompting}
Amir Bar, Yossi Gandelsman, Trevor Darrell, Amir Globerson, and Alexei~A Efros.
\newblock Visual prompting via image inpainting.
\newblock In \emph{NeurIPS}, 2022.

\bibitem[Brown et~al.(2020)Brown, Mann, Ryder, Subbiah, Kaplan, Dhariwal,
  Neelakantan, Shyam, Sastry, Askell, et~al.]{brown2020gpt3}
Tom Brown, Benjamin Mann, Nick Ryder, Melanie Subbiah, Jared~D Kaplan, Prafulla
  Dhariwal, Arvind Neelakantan, Pranav Shyam, Girish Sastry, Amanda Askell,
  et~al.
\newblock Language models are few-shot learners.
\newblock In \emph{NeurIPS}, 2020.

\bibitem[Chang et~al.(2015)Chang, Funkhouser, Guibas, Hanrahan, Huang, Li,
  Savarese, Savva, Song, Su, et~al.]{chang2015shapenet}
Angel~X Chang, Thomas Funkhouser, Leonidas Guibas, Pat Hanrahan, Qixing Huang,
  Zimo Li, Silvio Savarese, Manolis Savva, Shuran Song, Hao Su, et~al.
\newblock {ShapeNet}: An information-rich 3d model repository.
\newblock \emph{arXiv preprint arXiv:1512.03012}, 2015.

\bibitem[Dong et~al.(2022)Dong, Li, Dai, Zheng, Ma, Li, Xia, Xu, Wu, Liu,
  et~al.]{dong2022survey}
Qingxiu Dong, Lei Li, Damai Dai, Ce Zheng, Jingyuan Ma, Rui Li, Heming Xia,
  Jingjing Xu, Zhiyong Wu, Tianyu Liu, et~al.
\newblock A survey on in-context learning.
\newblock \emph{arXiv preprint arXiv:2301.00234}, 2022.

\bibitem[Dong et~al.(2023)Dong, Qi, Zhang, Zhang, Sun, Ge, Yi, and
  Ma]{dong2023act}
Runpei Dong, Zekun Qi, Linfeng Zhang, Junbo Zhang, Jianjian Sun, Zheng Ge, Li
  Yi, and Kaisheng Ma.
\newblock Autoencoders as cross-modal teachers: Can pretrained 2d image
  transformers help 3d representation learning?
\newblock In \emph{ICLR}, 2023.

\bibitem[Fan et~al.(2017)Fan, Su, and Guibas]{fan2017psgn}
Haoqiang Fan, Hao Su, and Leonidas~J Guibas.
\newblock A point set generation network for 3d object reconstruction from a
  single image.
\newblock In \emph{CVPR}, 2017.

\bibitem[Fang et~al.(2023)Fang, Li, Li, Buhmann, Loy, and Liu]{fang2023pic}
Zhongbin Fang, Xiangtai Li, Xia Li, Joachim~M Buhmann, Chen~Change Loy, and
  Mengyuan Liu.
\newblock Explore in-context learning for 3d point cloud understanding.
\newblock In \emph{NeurIPS}, 2023.

\bibitem[Groueix et~al.(2018)Groueix, Fisher, Kim, Russell, and
  Aubry]{groueix2018coded}
Thibault Groueix, Matthew Fisher, Vladimir~G Kim, Bryan~C Russell, and Mathieu
  Aubry.
\newblock {3D-CODED}: 3d correspondences by deep deformation.
\newblock In \emph{ECCV}, 2018.

\bibitem[Guo et~al.(2021)Guo, Cai, Liu, Mu, Martin, and Hu]{guo2021pct}
Meng-Hao Guo, Jun-Xiong Cai, Zheng-Ning Liu, Tai-Jiang Mu, Ralph~R Martin, and
  Shi-Min Hu.
\newblock {PCT}: Point cloud transformer.
\newblock \emph{Computational Visual Media}, 7:\penalty0 187--199, 2021.

\bibitem[Hendel et~al.(2023)Hendel, Geva, and Globerson]{hendel2023taskvectors}
Roee Hendel, Mor Geva, and Amir Globerson.
\newblock In-context learning creates task vectors.
\newblock In \emph{Findings of EMNLP}, 2023.

\bibitem[Holland and Welsch(1977)]{holland1977irls}
Paul~W. Holland and Roy~E. Welsch.
\newblock Robust regression using iteratively reweighted least-squares.
\newblock \emph{Communications in Statistics---Theory and Methods}, 6\penalty0
  (9):\penalty0 813--827, 1977.

\bibitem[Hu et~al.(2020)Hu, Yang, Xie, Rosa, Guo, Wang, Trigoni, and
  Markham]{hu2020randlanet}
Qingyong Hu, Bo Yang, Linhai Xie, Stefano Rosa, Yulan Guo, Zhihua Wang, Niki
  Trigoni, and Andrew Markham.
\newblock {RandLA-Net}: Efficient semantic segmentation of large-scale point
  clouds.
\newblock In \emph{CVPR}, 2020.

\bibitem[Huang et~al.(2021)Huang, Gojcic, Usvyatsov, Wieser, and
  Schindler]{huang2021predator}
Shengyu Huang, Zan Gojcic, Mikhail Usvyatsov, Andreas Wieser, and Konrad
  Schindler.
\newblock {PREDATOR}: Registration of 3d point clouds with low overlap.
\newblock In \emph{CVPR}, 2021.

\bibitem[Jiang et~al.(2020{\natexlab{a}})Jiang, Huang, Tagliasacchi, and
  Guibas]{jiang2020shapeflow}
Chiyu Jiang, Jingwei Huang, Andrea Tagliasacchi, and Leonidas~J Guibas.
\newblock {ShapeFlow}: Learnable deformation flows among 3d shapes.
\newblock In \emph{NeurIPS}, 2020{\natexlab{a}}.

\bibitem[Jiang et~al.(2024{\natexlab{a}})Jiang, Zhou, Li, Lu, Wang, Ma, Chang,
  and Zhang]{jiang2024dgpic}
Jincen Jiang, Qianyu Zhou, Yuhang Li, Xuequan Lu, Meili Wang, Lizhuang Ma, Jian
  Chang, and Jian~Jun Zhang.
\newblock {DG-PIC}: Domain generalized point-in-context learning for point
  cloud understanding.
\newblock In \emph{ECCV}, 2024{\natexlab{a}}.

\bibitem[Jiang et~al.(2024{\natexlab{b}})Jiang, Zhou, Li, Zhao, Wang, Ma,
  Chang, Zhang, and Lu]{jiang2024pcotta}
Jincen Jiang, Qianyu Zhou, Yuhang Li, Xinkui Zhao, Meili Wang, Lizhuang Ma,
  Jian Chang, Jian~Jun Zhang, and Xuequan Lu.
\newblock {PCoTTA}: Continual test-time adaptation for multi-task point cloud
  understanding.
\newblock In \emph{NeurIPS}, 2024{\natexlab{b}}.

\bibitem[Jiang et~al.(2026)Jiang, Zhou, Li, Su, Wang, Chang, Zhang, and
  Lu]{jiang2026sadg}
Jincen Jiang, Qianyu Zhou, Yuhang Li, Kui Su, Meili Wang, Jian Chang, Jian~Jun
  Zhang, and Xuequan Lu.
\newblock Mamba learns in context: Structure-aware domain generalization for
  multi-task point cloud understanding.
\newblock In \emph{CVPR}, 2026.

\bibitem[Jiang et~al.(2020{\natexlab{b}})Jiang, Zhao, Shi, Liu, Fu, and
  Jia]{jiang2020pointgroup}
Li Jiang, Hengshuang Zhao, Shaoshuai Shi, Shu Liu, Chi-Wing Fu, and Jiaya Jia.
\newblock {PointGroup}: Dual-set point grouping for 3d instance segmentation.
\newblock In \emph{CVPR}, 2020{\natexlab{b}}.

\bibitem[Kossen et~al.(2024)Kossen, Gal, and Rainforth]{kossen2023incontext}
Jannik Kossen, Yarin Gal, and Tom Rainforth.
\newblock In-context learning learns label relationships but is not
  conventional learning.
\newblock In \emph{ICLR}, 2024.

\bibitem[Li and Harada(2022)]{li2022ndp}
Yang Li and Tatsuya Harada.
\newblock Non-rigid point cloud registration with neural deformation pyramid.
\newblock In \emph{NeurIPS}, 2022.

\bibitem[Lin et~al.(2026)Lin, Deng, Lei, and Li]{lin2026deformpic}
Chengxing Lin, Jinhong Deng, Yinjie Lei, and Wen Li.
\newblock Deformation-based in-context learning for point cloud understanding.
\newblock In \emph{CVPR}, 2026.

\bibitem[Liu et~al.(2026)Liu, Fang, Li, Buhmann, Ye, Li, and Loy]{liu2026picpp}
Mengyuan Liu, Zhongbin Fang, Xia Li, Joachim~M Buhmann, Deheng Ye, Xiangtai Li,
  and Chen~Change Loy.
\newblock Point-in-context: Understanding point cloud via in-context learning.
\newblock \emph{IJCV}, 2026.
\newblock arXiv:2404.12352.

\bibitem[Liu et~al.(2024)Liu, Ye, Xing, and Zou]{liu2024icv}
Sheng Liu, Haotian Ye, Lei Xing, and James~Y Zou.
\newblock In-context vectors: Making in context learning more effective and
  controllable through latent space steering.
\newblock In \emph{ICML}, 2024.

\bibitem[Liu et~al.(2019)Liu, Qi, and Guibas]{liu2019flownet3d}
Xingyu Liu, Charles~R Qi, and Leonidas~J Guibas.
\newblock {FlowNet3D}: Learning scene flow in 3d point clouds.
\newblock In \emph{CVPR}, 2019.

\bibitem[Loshchilov and Hutter(2019)]{loshchilov2019adamw}
Ilya Loshchilov and Frank Hutter.
\newblock Decoupled weight decay regularization.
\newblock In \emph{ICLR}, 2019.

\bibitem[Mildenhall et~al.(2020)Mildenhall, Srinivasan, Tancik, Barron,
  Ramamoorthi, and Ng]{mildenhall2020nerf}
Ben Mildenhall, Pratul~P. Srinivasan, Matthew Tancik, Jonathan~T. Barron, Ravi
  Ramamoorthi, and Ren Ng.
\newblock {NeRF}: Representing scenes as neural radiance fields for view
  synthesis.
\newblock In \emph{ECCV}, 2020.

\bibitem[Pang et~al.(2022)Pang, Wang, Tay, Liu, Tian, and
  Yuan]{pang2022pointmae}
Yatian Pang, Wenxiao Wang, Francis~EH Tay, Wei Liu, Yonghong Tian, and Li Yuan.
\newblock Masked autoencoders for point cloud self-supervised learning.
\newblock In \emph{ECCV}, 2022.

\bibitem[Qi et~al.(2017{\natexlab{a}})Qi, Su, Mo, and Guibas]{qi2017pointnet}
Charles~R Qi, Hao Su, Kaichun Mo, and Leonidas~J Guibas.
\newblock {PointNet}: Deep learning on point sets for 3d classification and
  segmentation.
\newblock In \emph{CVPR}, 2017{\natexlab{a}}.

\bibitem[Qi et~al.(2017{\natexlab{b}})Qi, Yi, Su, and Guibas]{qi2017pointnet2}
Charles~Ruizhongtai Qi, Li Yi, Hao Su, and Leonidas~J Guibas.
\newblock {PointNet++}: Deep hierarchical feature learning on point sets in a
  metric space.
\newblock In \emph{NeurIPS}, 2017{\natexlab{b}}.

\bibitem[Qi et~al.(2019)Qi, Litany, He, and Guibas]{qi2019votenet}
Charles~R Qi, Or Litany, Kaiming He, and Leonidas~J Guibas.
\newblock Deep {Hough} voting for 3d object detection in point clouds.
\newblock In \emph{ICCV}, 2019.

\bibitem[Qi et~al.(2023)Qi, Dong, Fan, Ge, Zhang, Ma, and Yi]{qi2023recon}
Zekun Qi, Runpei Dong, Guofan Fan, Zheng Ge, Xiangyu Zhang, Kaisheng Ma, and Li
  Yi.
\newblock Contrast with reconstruct: Contrastive 3d representation learning
  guided by generative pretraining.
\newblock In \emph{ICML}, 2023.

\bibitem[Qin et~al.(2022)Qin, Yu, Wang, Guo, Peng, and
  Xu]{qin2022geotransformer}
Zheng Qin, Hao Yu, Changjian Wang, Yulan Guo, Yuxing Peng, and Kai Xu.
\newblock Geometric transformer for fast and robust point cloud registration.
\newblock In \emph{CVPR}, 2022.

\bibitem[Rakotosaona et~al.(2020)Rakotosaona, La~Barbera, Guerrero, Mitra, and
  Ovsjanikov]{rakotosaona2020pointcleannet}
Marie-Julie Rakotosaona, Vittorio La~Barbera, Paul Guerrero, Niloy~J Mitra, and
  Maks Ovsjanikov.
\newblock {PointCleanNet}: Learning to denoise and remove outliers from dense
  point clouds.
\newblock \emph{Computer Graphics Forum}, 39\penalty0 (1), 2020.

\bibitem[Shao et~al.(2025)Shao, Liu, Wang, Luo, Wang, and Xiao]{shao2025micas}
Feifei Shao, Ping Liu, Zhao Wang, Yawei Luo, Hongwei Wang, and Jun Xiao.
\newblock {MICAS}: Multi-grained in-context adaptive sampling for 3d point
  cloud processing.
\newblock In \emph{CVPR}, 2025.

\bibitem[Tang et~al.(2022)Tang, Markhasin, Wang, Thies, and
  Nie{\ss}ner]{tang2022nsdp}
Jiapeng Tang, Lev Markhasin, Bi Wang, Justus Thies, and Matthias Nie{\ss}ner.
\newblock Neural shape deformation priors.
\newblock In \emph{NeurIPS}, 2022.

\bibitem[Uy et~al.(2019)Uy, Pham, Hua, Nguyen, and Yeung]{uy2019scanobjectnn}
Mikaela~Angelina Uy, Quang-Hieu Pham, Binh-Son Hua, Thanh Nguyen, and Sai-Kit
  Yeung.
\newblock Revisiting point cloud classification: A new benchmark dataset and
  classification model on real-world data.
\newblock In \emph{ICCV}, 2019.

\bibitem[Vaswani et~al.(2017)Vaswani, Shazeer, Parmar, Uszkoreit, Jones, Gomez,
  Kaiser, and Polosukhin]{vaswani2017attention}
Ashish Vaswani, Noam Shazeer, Niki Parmar, Jakob Uszkoreit, Llion Jones,
  Aidan~N Gomez, {\L}ukasz Kaiser, and Illia Polosukhin.
\newblock Attention is all you need.
\newblock In \emph{NeurIPS}, 2017.

\bibitem[Wang et~al.(2023{\natexlab{a}})Wang, Wang, Cao, Shen, and
  Huang]{wang2023painter}
Xinlong Wang, Wen Wang, Yue Cao, Chunhua Shen, and Tiejun Huang.
\newblock Images speak in images: A generalist painter for in-context visual
  learning.
\newblock In \emph{CVPR}, 2023{\natexlab{a}}.

\bibitem[Wang et~al.(2023{\natexlab{b}})Wang, Zhang, Cao, Wang, Shen, and
  Huang]{wang2023seggpt}
Xinlong Wang, Xiaosong Zhang, Yue Cao, Wen Wang, Chunhua Shen, and Tiejun
  Huang.
\newblock {SegGPT}: Segmenting everything in context.
\newblock In \emph{ICCV}, 2023{\natexlab{b}}.

\bibitem[Wang and Solomon(2019)]{wang2019dcp}
Yue Wang and Justin~M Solomon.
\newblock Deep closest point: Learning representations for point cloud
  registration.
\newblock In \emph{ICCV}, 2019.

\bibitem[Wang et~al.(2019)Wang, Sun, Liu, Sarma, Bronstein, and
  Solomon]{wang2019dgcnn}
Yue Wang, Yongbin Sun, Ziwei Liu, Sanjay~E Sarma, Michael~M Bronstein, and
  Justin~M Solomon.
\newblock Dynamic graph {CNN} for learning on point clouds.
\newblock \emph{ACM Transactions on Graphics}, 38\penalty0 (5), 2019.

\bibitem[Wang et~al.(2023{\natexlab{c}})Wang, Jiang, Lu, He, Chen, Wang, Zhou,
  et~al.]{wang2023promptdiffusion}
Zhendong Wang, Yifan Jiang, Yadong Lu, Pengcheng He, Weizhu Chen, Zhangyang
  Wang, Mingyuan Zhou, et~al.
\newblock In-context learning unlocked for diffusion models.
\newblock In \emph{NeurIPS}, 2023{\natexlab{c}}.

\bibitem[Wang et~al.(2025)Wang, Zhang, Zhou, and Lu]{wang2025unipre3d}
Ziyi Wang, Yanran Zhang, Jie Zhou, and Jiwen Lu.
\newblock {UniPre3D}: Unified pre-training of 3d point cloud models with
  cross-modal gaussian splatting.
\newblock In \emph{CVPR}, 2025.

\bibitem[Wu et~al.(2020)Wu, Wang, Li, Liu, and Fuxin]{wu2020pointpwc}
Wenxuan Wu, Zhi~Yuan Wang, Zhuwen Li, Wei Liu, and Li Fuxin.
\newblock {PointPWC-Net}: Cost volume on point clouds for (self-)supervised
  scene flow estimation.
\newblock In \emph{ECCV}, 2020.

\bibitem[Wu et~al.(2024)Wu, Jiang, Wang, Liu, Liu, Qiao, Ouyang, He, and
  Zhao]{wu2024pointtransformer3}
Xiaoyang Wu, Li Jiang, Peng-Shuai Wang, Zhijian Liu, Xihui Liu, Yu Qiao, Wanli
  Ouyang, Tong He, and Hengshuang Zhao.
\newblock {Point Transformer V3}: Simpler, faster, stronger.
\newblock In \emph{CVPR}, 2024.

\bibitem[Wu et~al.(2015)Wu, Song, Khosla, Yu, Zhang, Tang, and
  Xiao]{wu2015modelnet}
Zhirong Wu, Shuran Song, Aditya Khosla, Fisher Yu, Linguang Zhang, Xiaoou Tang,
  and Jianxiong Xiao.
\newblock 3d {ShapeNets}: A deep representation for volumetric shapes.
\newblock In \emph{CVPR}, 2015.

\bibitem[Yi et~al.(2016)Yi, Kim, Ceylan, Shen, Yan, Su, Lu, Huang, Sheffer, and
  Guibas]{yi2016shapenetpart}
Li Yi, Vladimir~G Kim, Duygu Ceylan, I-Chao Shen, Mengyan Yan, Hao Su, Cewu Lu,
  Qixing Huang, Alla Sheffer, and Leonidas Guibas.
\newblock A scalable active framework for region annotation in 3d shape
  collections.
\newblock \emph{ACM Transactions on Graphics}, 35\penalty0 (6), 2016.

\bibitem[Yu et~al.(2022)Yu, Tang, Rao, Huang, Zhou, and Lu]{yu2022pointbert}
Xumin Yu, Lulu Tang, Yongming Rao, Tiejun Huang, Jie Zhou, and Jiwen Lu.
\newblock {Point-BERT}: Pre-training 3d point cloud transformers with masked
  point modeling.
\newblock In \emph{CVPR}, 2022.

\bibitem[Zhang et~al.(2026)Zhang, Shao, Luo, Liu, Liu, Tang, Wang, Wang, and
  Xiao]{zhang2026promptpath}
Hangrui Zhang, Feifei Shao, Yawei Luo, Ping Liu, Jiaxiang Liu, Zuoqi Tang, Zhao
  Wang, Hongwei Wang, and Jun Xiao.
\newblock {PromptPath}: Prompt-adaptive computational pathways for in-context
  learning.
\newblock \emph{arXiv preprint arXiv:2608.02129}, 2026.

\bibitem[Zhang et~al.(2022)Zhang, Guo, Gao, Fang, Zhao, Wang, Qiao, and
  Li]{zhang2022pointm2ae}
Renrui Zhang, Ziyu Guo, Peng Gao, Rongyao Fang, Bin Zhao, Dong Wang, Yu Qiao,
  and Hongsheng Li.
\newblock {Point-M2AE}: Multi-scale masked autoencoders for hierarchical point
  cloud pre-training.
\newblock In \emph{NeurIPS}, 2022.

\bibitem[Zhang et~al.(2023)Zhang, Wang, Qiao, Gao, and Li]{zhang2023i2pmae}
Renrui Zhang, Liuhui Wang, Yu Qiao, Peng Gao, and Hongsheng Li.
\newblock Learning 3d representations from 2d pre-trained models via
  image-to-point masked autoencoders.
\newblock In \emph{CVPR}, 2023.

\bibitem[Zhang et~al.(2024)Zhang, Zhang, and Yan]{zhang2024pcpmae}
Xiangdong Zhang, Shaofeng Zhang, and Junchi Yan.
\newblock {PCP-MAE}: Learning to predict centers for point masked autoencoders.
\newblock In \emph{NeurIPS}, 2024.

\bibitem[Zhao et~al.(2021)Zhao, Jiang, Jia, Torr, and
  Koltun]{zhao2021pointtransformer}
Hengshuang Zhao, Li Jiang, Jiaya Jia, Philip~HS Torr, and Vladlen Koltun.
\newblock Point transformer.
\newblock In \emph{ICCV}, 2021.

\end{thebibliography}
}
\clearpage
\appendix
\section*{Appendix}

This appendix describes the evaluation protocols, training data and rule construction (\cref{sec:s_protocol,sec:s_data,sec:s_rules}), followed by model and training details (\cref{sec:s_arch}) and baseline settings (\cref{sec:s_baselines}). Extended benchmark comparisons and computational costs are provided in \cref{sec:s_levels,sec:s_compute}. More qualitative results, including examples across difficulty levels and predictions under different prompts, are presented in \cref{sec:s_qual}. Failure cases are examined in \cref{sec:s_failure_cases}.

\section{Evaluation protocols}
\label{sec:s_protocol}

\paragraph{Part segmentation protocols.}
ShapeNet In-Context represents its 50 part labels by 50 fixed 3D label points \cite{fang2023pic}. In the benchmark's patch-level protocol, input patches are formed from spatial neighbours of sampled query centres. The corresponding target patches are formed from the 32 nearest neighbours of each centre's label point in label space. Since points with the same label coincide in this space, these target patches typically contain a single part label. This supervision encourages PIC and DeformPIC to produce a uniform label within each patch. To match this output format during evaluation, we use Field-PIC's predicted label at each patch centre for all points in that patch.

For per-point evaluation, each point in a query patch is scored using its own predicted label and ground-truth label.

In both protocols, predicted and target codes are decoded by nearest-neighbour matching to the same 50 fixed label points. For each test pair, we average IoU over the part labels present in the query's evaluation ground truth. We then average these scores across all 11,496 test pairs to obtain mIoU.

\paragraph{Geometric tasks.}
Reconstruction, denoising and registration are evaluated using $\ell_2$ Chamfer distance (CD$\times10^3$) between the predicted query point cloud and its benchmark target. Reconstruction uses the dense target point cloud, and denoising uses the clean target point cloud. For standalone denoising, we evaluate Field-PIC's complete 1024-point output (\cref{sec:s_arch}). Results are reported at each of the five difficulty levels and averaged across levels.

\paragraph{Out-of-domain prompts.}
We use the out-of-domain datasets, tasks, and evaluation metrics of DeformPIC \cite{lin2026deformpic}. For each query, we sample a prompt example from the same dataset and task. We construct the prompt pair from that example's clean target point cloud, applying the benchmark's task-specific transformation at the query's difficulty level to generate the prompt input. For registration, we use the query's rotation and follow the benchmark's target coordinate convention. All methods in the out-of-domain tables use this construction.

\section{Training data}
\label{sec:s_data}

\paragraph{Benchmark tasks in field form.}
We express each ShapeNet In-Context prompt pair in the field representation of \cref{sec:field}. Using its pointwise input--target associations, we construct geometric targets $\Yp$ and attribute codes $\mathbf{A}_p$ at the prompt input points. For registration, $\Yp$ contains the target positions and attribute codes are zero.

For part segmentation and denoising, $\Yp=\Xp$. Segmentation uses the benchmark's 3D label points as attribute codes. For denoising, perturbed prompt points are identified from coordinate differences between corresponding points in the prompt input and its clean target. Perturbed and unperturbed points receive distinct remove and keep codes sampled for the episode.

For reconstruction, the benchmark pads sparse inputs with zero rows to form fixed-size arrays. These padding rows are replaced with carriers sampled by adding Gaussian noise to randomly selected observed points. The perturbation scale is proportional to the mean nearest-neighbour distance between observed points and is clipped to a fixed range. Each prompt carrier is assigned its nearest non-padding point in the dense prompt target as its geometric target. Observed prompt points retain their input positions as targets. Attribute codes are zero.

\paragraph{Random-code labelling episodes.}
Each training batch is replaced with probability 0.25 by a random-code labelling batch. The four labelling tasks are sampled with equal probability, and each episode contains a single task. Labels within an episode receive distinct codes from a fixed set of 3D label points. The assignment is shared between prompt and query and resampled for each episode to encourage prompt-dependent attribute prediction.

\emph{Part labelling} assigns a code to each part. \emph{Plane labelling} assigns two codes to the two sides of a randomly sampled plane. \emph{Band labelling} partitions the coordinate interval along a random direction into equal-width bands and assigns a code to each band. \emph{Noise marking} perturbs a subset of existing points and assigns separate codes to perturbed and unperturbed points.

All four tasks use the same source datasets and training splits as ShapeNet In-Context. Both prompt and query shapes are sampled from the training split. Part labelling uses ShapeNetPart shapes from all 16 categories, with prompt and query drawn from the same category. The other three tasks independently sample prompt and query shapes from ShapeNet-55.

\section{ShapeNet In-Context Rules}
\label{sec:s_rules}

The rule set uses the same source datasets and train/test splits as ShapeNet In-Context. For part removal, part merging, and both task compositions, the sampling pool includes all 16 ShapeNetPart categories. Each episode pairs a training-split prompt with a test-split query from the same category. Region cropping independently samples its prompt and query shapes from the ShapeNet-55 training and test splits, respectively. Each episode applies the same operation parameters to the prompt and query. Each task uses 2000 fixed evaluation episodes shared by all methods.

Each rule episode uses the field representation of \cref{sec:field}. For part editing and joint denoising and segmentation, geometric targets equal input positions and attribute codes represent the rule labels. For part removal and region cropping, the codes indicate removal or retention. The episode specification designates the remove code used in output construction (\cref{sec:gated}).

\paragraph{Part removal.}
Each episode selects one part label present in both shapes and marks its points with the remove code (2000 episodes).

\paragraph{Region cropping.}
A randomly sampled plane defines the region to remove. Points on the same side of the plane receive the remove code in both prompt and query (2000 episodes). The spatial partitioning rule is shared with plane labelling during training.

\paragraph{Part merging.}
Each prompt--query pair contains at least three distinct part labels across the two shapes. Three labels are partitioned into two groups. Four or more labels are partitioned into two or three groups. Every partition has at least two nonempty groups and merges at least two original parts. Each group receives a random code, with the same part-to-code mapping used for prompt and query (2000 episodes).

\paragraph{Joint denoising and segmentation.}
A subset of existing points in each shape is perturbed using the clipped Gaussian noise distribution of ShapeNet In-Context. Prompt and query share one of five noise levels, with 400 episodes per level. Every query part label is present in the full prompt shape. Perturbed points receive the remove code, while unperturbed points receive per-episode part codes.

\paragraph{Joint reconstruction and segmentation.}
This task uses the same 2000 prompt--query pairs and part codes as joint denoising and segmentation, with 400 episodes at each of five sparsity levels. Each demonstration pairs a sparse input with a dense target labelled by the episode's part codes.

\paragraph{Evaluation.}
Prompt construction for each method is described in \cref{sec:s_baselines}. For all learned methods, predictions are decoded by nearest-neighbour matching to the codes present in the prompt, using distances in the 3D label-code space.

As a non-learned reference, \emph{nearest-neighbour transfer} assigns each query point the label of its nearest prompt input point. This matching uses distances in spatial coordinates.

Part removal and region cropping are evaluated by deletion F1. Part merging reports label accuracy and mIoU over the merged groups. Labels are scored at each method's output locations using the nearest query point's ground-truth group. Joint denoising and segmentation reports deletion F1, label accuracy and part mIoU. Its label metrics are computed on points that should be retained, with incorrect removals counted as errors.

Joint reconstruction and segmentation reports CD, label accuracy and part mIoU on the complete query target. Each target point receives the predicted label of its nearest reconstructed point.

mIoU averages IoU over ground-truth groups for part merging and ground-truth parts for the two compositions. Each metric is computed per episode and then averaged over the evaluation set. \Cref{tab:rules} reports the mean across five levels for each composition. Per-level results are provided in \cref{tab:s_denoise_seg_levels,tab:s_reconstruction_seg_levels}.

The generator script will be released with the paper.

\section{Architecture and training details}
\label{sec:s_arch}

Following \cref{sec:transfer}, we fit the affine transform $\T$ to observed prompt correspondences using iteratively reweighted least squares \cite{holland1977irls} and compute the geometric residuals $\mathbf{r}_i$ in the input coordinate frame. Prompt inputs comprise positions $\x_i$, residuals $\mathbf{r}_i$, attribute codes $\mathbf{a}_i$ and local geometric features $\mathbf{f}_i$. Query inputs comprise $\x_j$ and $\mathbf{f}_j$.

The four-dimensional geometric features $\mathbf{f}_i$ and $\mathbf{f}_j$ each consist of an observation flag and a three-dimensional displacement from the point to its orthogonal projection onto a locally fitted plane. At each read, the observation flag is one for the points used as surface observations and zero for newly sampled carriers. Retained points and carriers at their demonstrated or predicted positions provide the surface observations for a subsequent read. The plane is fitted to the eight nearest observed points, excluding the point itself when it is observed. This construction is used for prompt and query clouds across all tasks.

Prompt and query inputs are each grouped into 64 patches by farthest-point sampling \cite{qi2017pointnet2}, with each patch containing the 32 nearest neighbours of its centre. A point may occur in multiple patches. In the transfer equations (\cref{eq:attn,eq:pos,eq:attr}), $i$ and $j$ index these point occurrences in prompt and query patches, respectively. PointNet-style encoders aggregate the pointwise inputs within each patch into a token \cite{qi2017pointnet,yu2022pointbert}.

Learned type embeddings distinguish prompt and query tokens. A shared transformer processes both token sets jointly, using 12 blocks, a hidden dimension of 384 and six attention heads per block. Two-layer MLP heads combine each transformed patch token with Fourier encodings \cite{mildenhall2020nerf} of the point's absolute and patch-relative positions and its local geometric features $\mathbf{f}_i$ or $\mathbf{f}_j$. Separate query and key heads produce 64-dimensional correspondence features $\mathbf{q}^s_j$ and $\mathbf{k}^s_i$ for $s\in\{\mathrm{pos},\mathrm{attr}\}$. The geometric and attribute correspondence weights $\alpha^{\mathrm{pos}}_{ji}$ and $\alpha^{\mathrm{attr}}_{ji}$ are computed as in \cref{eq:attn}, with a shared learnable spatial scale $\beta$ initialised to 200.

The geometric correction $\mathbf{c}^{\mathrm{pos}}_j$ is the sum of the outputs of a pointwise correction head and a learned local geometric operator. The local operator aggregates features from the 12 nearest observed query points and combines them with the pointwise features to predict a local contribution to $\mathbf{c}^{\mathrm{pos}}_j$ at each observed query point and carrier. Geometric residuals $\mathbf{r}_i$ and corrections $\mathbf{c}^{\mathrm{pos}}_j$ are applied in the input coordinate frame before $\T$.

We zero-initialise the output layers of the query-feature heads, correction heads and local operator. At initialisation, the model therefore interpolates prompt residuals and attributes using the spatial kernel. Field-PIC has 23.3 million parameters.

\paragraph{Output construction details.}
Geometry and attributes are inferred from the retained prompt and query points (\cref{sec:gated}). Prompt carriers receive geometric targets and, when available, part codes from their nearest dense target points. For labelled carriers, the predicted query positions and corresponding prompt target positions form the inputs to a further read, while observed coordinates and prompt targets remain fixed. The resulting position and attribute predictions define the output. Local features, patch neighbourhoods and the affine transform are computed from the point sets supplied to each read.

Standalone denoising uses carrier-based reconstruction from the retained prompt and query points (\cref{sec:s_data}). Prompt carrier targets come from the clean prompt target, with zero attribute codes, and retained query positions remain fixed.

Farthest-point sampling selects 1024 points for fixed-size outputs. For labelled outputs, pointwise predictions are decoded as described below, with each sampled point retaining its source point's label.

\paragraph{Pointwise output assembly.}
When multiple predictions refer to the same query point, majority voting determines its label. The point's attribute code and displacement are taken from one prediction whose decoded label matches the majority vote. Each query point outside the sampled patches receives the attribute and displacement predicted for its nearest covered query point.

\paragraph{Training losses.}
For each query point occurrence $j$ in the sampled patches, let $\y_j$ and $\mathbf{a}_j$ denote its target position and attribute code. We minimise
\begin{equation}
\mathcal{L}=\mathcal{L}_{\mathrm{pos}}+\mathcal{L}_{\mathrm{attr}}
+\mathcal{L}_{\mathrm{corr}}+100\,\mathcal{L}_{\mathrm{CD}}.
\label{eq:s_loss}
\end{equation}
Each term is averaged over its own supervision set within the batch and is zero when that set is empty.

\emph{Position loss.}
Let $\mathcal{V}_{\mathrm{pos}}$ contain the supervised observed query points, excluding perturbed points in denoising. We apply a smooth L1 penalty to the Euclidean position error:
\begin{equation}
\begin{aligned}
\mathcal{L}_{\mathrm{pos}}
&=\frac{1}{|\mathcal{V}_{\mathrm{pos}}|}
\sum_{j\in\mathcal{V}_{\mathrm{pos}}}
\rho_\delta(\|\hat{\y}_j-\y_j\|_2),\\
\rho_\delta(r)&=
\begin{cases}
r^2/(2\delta), & 0\le r<\delta,\\
r-\delta/2, & r\ge\delta,
\end{cases}
\end{aligned}
\end{equation}
where $\delta=0.02$. Observed reconstruction points are included in $\mathcal{V}_{\mathrm{pos}}$. Carriers are supervised by the reconstruction loss below.

\emph{Attribute loss.}
For the labelled query points $\mathcal{V}_{\mathrm{attr}}$, we minimise the Euclidean code error:
\begin{equation}
\mathcal{L}_{\mathrm{attr}}
=\frac{1}{|\mathcal{V}_{\mathrm{attr}}|}
\sum_{j\in\mathcal{V}_{\mathrm{attr}}}
\|\hat{\mathbf{a}}_j-\mathbf{a}_j\|_2.
\end{equation}

\emph{Correspondence loss.}
For query point $j$, let $\mathcal{P}_j$ contain the sampled prompt points with the same target label in its episode. We supervise attribute correspondences on $\mathcal{V}_{\mathrm{corr}}=\{j\in\mathcal{V}_{\mathrm{attr}}:\mathcal{P}_j\ne\varnothing\}$:
\begin{equation}
\mathcal{L}_{\mathrm{corr}}
=-\frac{1}{|\mathcal{V}_{\mathrm{corr}}|}
\sum_{j\in\mathcal{V}_{\mathrm{corr}}}
\log\!\left(\sum_{i\in\mathcal{P}_j}\alpha^{\mathrm{attr}}_{ji}\right).
\end{equation}
Here, $\alpha^{\mathrm{attr}}_{ji}$ is the attribute-attention weight from query point $j$ to prompt point $i$.

\emph{Reconstruction loss.}
For each reconstruction episode $b$, let $\widehat{Y}_b$ contain all predicted query patch points and $Y_b$ be the dense query target. We use the symmetric squared-Euclidean Chamfer distance:
\begin{equation}
\begin{aligned}
\operatorname{CD}(U,V)
&=\frac{1}{|U|}\sum_{\mathbf{u}\in U}\min_{\mathbf{v}\in V}
\|\mathbf{u}-\mathbf{v}\|_2^2\\
&\quad+\frac{1}{|V|}\sum_{\mathbf{v}\in V}\min_{\mathbf{u}\in U}
\|\mathbf{v}-\mathbf{u}\|_2^2.
\end{aligned}
\end{equation}
Averaging over the reconstruction episodes $\mathcal{B}_{\mathrm{rec}}$ in the batch gives
\begin{equation}
\mathcal{L}_{\mathrm{CD}}
=\frac{1}{|\mathcal{B}_{\mathrm{rec}}|}
\sum_{b\in\mathcal{B}_{\mathrm{rec}}}
\operatorname{CD}(\widehat{Y}_b,Y_b).
\end{equation}

\paragraph{Optimisation.}
We train with AdamW \cite{loshchilov2019adamw}, a batch size of 128, and a peak learning rate of $2\times10^{-4}$ with cosine decay over 300 epochs. Computational costs are reported in \cref{sec:s_compute}.

\section{Baseline settings}
\label{sec:s_baselines}

\paragraph{Random-code training.}
PIC-Cat + RC and DeformPIC + RC use their released training configurations: AdamW, batch size 128, and a 300-epoch cosine learning-rate schedule. We retain the learning rates reported in the original papers: $10^{-3}$ for PIC-Cat \cite{fang2023pic} and $10^{-4}$ for DeformPIC \cite{lin2026deformpic}. Both use the random-code labelling generators described in \cref{sec:s_data}, with the same batch-replacement probability of 0.25 as Field-PIC. Each generated episode is represented as a prompt input--target pair and a query input--target pair. Target points are the 3D codes assigned to the corresponding input points, following the models' segmentation representation. Rule evaluation follows \cref{sec:s_rules}.

\paragraph{Prompt representations.}
The following descriptions specify the prompt representations used for Field-PIC, PIC and DeformPIC, including the available +RC variants.

\emph{Registration.} Prompt input points and their geometric targets retain the benchmark's pointwise associations. PIC and DeformPIC encode both point clouds. Field-PIC can optionally use an affine transform $\T$ fitted to the observed prompt correspondences (\cref{sec:transfer}).

\emph{Part segmentation and editing.} The 3D label coordinates supplied as prompt targets to PIC and DeformPIC are used as attribute codes by Field-PIC. Field-PIC sets $\Yp=\Xp$, so its geometric target is a copy of the input point cloud. For part removal and region cropping, the same designated remove code is used to interpret each method's predictions. Label-code decoding follows \cref{sec:s_protocol,sec:s_rules}.

\emph{Standalone denoising.} The prompt contains a noisy input and its corresponding clean target. PIC and DeformPIC receive this pair as a geometric demonstration. Field-PIC derives remove and keep codes by comparing corresponding prompt coordinates and sets $\Yp=\Xp$ for the initial read. The clean prompt target also supplies the carrier targets used to restore a fixed-size output after point retention (\cref{sec:s_arch}).

\emph{Joint denoising and segmentation.} The prompt assigns the remove code to perturbed points and part codes to unperturbed points. Field-PIC reads this joint assignment, with its predicted attributes determining retention. PIC and DeformPIC first predict retention using a binary version of the assignment, in which the part codes are replaced by a common keep code. For all three methods, the second read uses the prompt points marked for retention with their original part codes and the query points retained by the first prediction. Field-PIC predicts positions and attributes, while PIC and DeformPIC predict labels at the retained query points.

\emph{Joint reconstruction and segmentation.} Each demonstration comprises a sparse input and a dense target with part codes. PIC and DeformPIC first use the sparse input and dense geometric target to reconstruct the query. They then use the dense prompt target as the prompt input and its part codes as the label target to segment the reconstruction. Field-PIC samples carriers around the observed prompt and query points. Each prompt carrier receives the position and part code of its nearest dense target point. Both reads use these geometric targets and attribute codes to predict query positions and labels, with carrier positions updated between reads as described in \cref{sec:s_arch}.

\section{Extended benchmark results}
\label{sec:s_levels}

\subsection{ShapeNet In-Context}
\label{sec:s_indomain_full}

\begin{table*}[t]
\caption{\textbf{Extended ShapeNet In-Context comparison.} Geometric tasks report CD ($\times10^{3}$) at each difficulty level and averaged across levels. Segmentation reports patch-level and per-point mIoU (\cref{sec:s_protocol}). Grey rows show task-specific and multitask reference models. Bold and underlined values indicate the best and second-best results among in-context methods, respectively. Methods marked $^{\dagger}$ score candidate prompts for each query and select the highest-scoring one, rather than sampling a prompt at random. $^{\ddagger}$: multitask heads implemented by the DeformPIC authors \cite{lin2026deformpic}. $^{*}$: The original reports do not explicitly distinguish patch-level from point-level segmentation evaluation. These scores are listed in the point column for reference. \ph{} denotes unreported results for the indicated protocol. For in-context methods, per-point results are missing where the required checkpoints or code were not publicly available.}
\label{tab:s_indomain_full}
\centering
\scriptsize
\setlength{\tabcolsep}{2pt}
\resizebox{\textwidth}{!}{%
\begin{tabular}{llcccccc|cccccc|cccccc|cc}
\toprule
& & \multicolumn{6}{c|}{Reconstruction $\downarrow$} & \multicolumn{6}{c|}{Denoising $\downarrow$} & \multicolumn{6}{c|}{Registration $\downarrow$} & \multicolumn{2}{c}{Seg. mIoU $\uparrow$} \\
Method & Venue & L1 & L2 & L3 & L4 & L5 & avg & L1 & L2 & L3 & L4 & L5 & avg & L1 & L2 & L3 & L4 & L5 & avg & patch & point \\
\midrule
\multicolumn{22}{c}{\textit{Task-specific: one model per task}} \\
\cmidrule(lr){1-22}
\rowcolor{gray!20}
PointNet \cite{qi2017pointnet} & CVPR'17 & 3.7 & 3.7 & 3.8 & 3.9 & 4.1 & 3.9 & 4.1 & 4.0 & 4.1 & 4.0 & 4.2 & 4.1 & 5.3 & 5.9 & 6.9 & 7.7 & 8.5 & 6.9 & \ph & 77.5$^{*}$ \\
\rowcolor{gray!20}
DGCNN \cite{wang2019dgcnn} & TOG'19 & 3.9 & 3.9 & 4.0 & 4.1 & 4.3 & 4.0 & 4.7 & 4.5 & 4.6 & 4.5 & 4.7 & 4.6 & 6.2 & 6.7 & 7.3 & 7.4 & 7.7 & 7.1 & \ph & 76.1$^{*}$ \\
\rowcolor{gray!20}
PCT \cite{guo2021pct} & CVM'21 & 2.4 & 2.4 & 2.5 & 2.6 & 3.0 & 2.6 & 2.3 & 2.2 & 2.2 & 2.2 & 2.3 & 2.2 & 5.3 & 5.7 & 6.3 & 6.9 & 7.2 & 6.3 & \ph & 79.5$^{*}$ \\
\rowcolor{gray!20}
ACT \cite{dong2023act} & ICLR'23 & 2.4 & 2.5 & 2.3 & 2.5 & 2.8 & 2.5 & 2.2 & 2.3 & 2.2 & 2.3 & 2.5 & 2.3 & 5.1 & 5.6 & 5.9 & 6.0 & 7.0 & 5.9 & \ph & 81.2$^{*}$ \\
\midrule
\multicolumn{22}{c}{\textit{Multitask: shared backbone + multiple task heads}} \\
\cmidrule(lr){1-22}
\rowcolor{gray!20}
PointNet \cite{qi2017pointnet} & CVPR'17 & 87.2 & 86.6 & 87.3 & 90.8 & 92.2 & 88.8 & 17.8 & 22.0 & 25.6 & 30.4 & 33.2 & 25.8 & 25.4 & 22.6 & 24.9 & 25.7 & 26.9 & 25.1 & \ph & 15.3$^{*}$ \\
\rowcolor{gray!20}
DGCNN \cite{wang2019dgcnn} & TOG'19 & 38.8 & 36.6 & 37.5 & 37.9 & 42.9 & 38.7 & 6.5 & 6.3 & 6.5 & 6.4 & 7.1 & 6.5 & 12.5 & 14.9 & 17.9 & 19.7 & 20.7 & 17.1 & \ph & 17.0$^{*}$ \\
\rowcolor{gray!20}
PCT \cite{guo2021pct} & CVM'21 & 34.7 & 44.1 & 49.9 & 50.0 & 52.3 & 46.2 & 11.2 & 10.3 & 10.7 & 10.2 & 10.5 & 10.6 & 24.4 & 26.0 & 29.6 & 32.8 & 34.7 & 29.5 & \ph & 16.7$^{*}$ \\
\midrule
\multicolumn{22}{c}{\textit{Multitask: pre-trained shared backbone + multiple task heads}} \\
\cmidrule(lr){1-22}
\rowcolor{gray!20}
Point-MAE \cite{pang2022pointmae} & ECCV'22 & 5.5 & 5.5 & 6.1 & 6.4 & 6.4 & 6.0 & 5.6 & 5.4 & 5.6 & 5.5 & 5.8 & 5.6 & 11.4 & 12.8 & 14.8 & 16.0 & 16.9 & 14.4 & \ph & 5.4$^{*}$ \\
\rowcolor{gray!20}
ACT \cite{dong2023act} & ICLR'23 & 7.4 & 6.6 & 6.5 & 6.6 & 7.0 & 6.8 & 7.3 & 6.8 & 7.0 & 6.8 & 7.2 & 7.0 & 12.2 & 14.4 & 19.4 & 25.5 & 29.0 & 20.1 & \ph & 12.1$^{*}$ \\
\rowcolor{gray!20}
I2P-MAE \cite{zhang2023i2pmae} & CVPR'23 & 17.0 & 16.0 & 16.7 & 17.2 & 18.5 & 17.1 & 20.6 & 20.4 & 20.1 & 18.3 & 18.8 & 19.6 & 32.5 & 31.3 & 31.1 & 31.6 & 31.2 & 31.5 & \ph & 22.6$^{*}$ \\
\rowcolor{gray!20}
ReCon \cite{qi2023recon} & ICML'23 & 12.4 & 12.1 & 12.4 & 12.5 & 13.1 & 12.5 & 20.4 & 24.5 & 27.2 & 29.2 & 32.5 & 26.8 & 14.7 & 16.3 & 19.2 & 21.5 & 22.5 & 18.8 & \ph & 7.7$^{*}$ \\
\rowcolor{gray!20}
PCP-MAE$^{\ddagger}$ \cite{zhang2024pcpmae} & NeurIPS'24 & 4.0 & 4.1 & 4.4 & 4.6 & 6.0 & 4.6 & 7.6 & 8.4 & 9.1 & 9.8 & 10.7 & 9.1 & 17.3 & 25.6 & 36.3 & 45.1 & 50.2 & 34.9 & \ph & 49.8$^{*}$ \\
\rowcolor{gray!20}
UniPre3D$^{\ddagger}$ \cite{wang2025unipre3d} & CVPR'25 & 3.9 & 4.0 & 4.2 & 4.3 & 5.6 & 4.4 & 10.3 & 10.9 & 11.6 & 12.2 & 13.3 & 11.6 & 18.2 & 26.3 & 36.5 & 44.9 & 49.7 & 35.1 & \ph & 44.0$^{*}$ \\
\midrule
\multicolumn{22}{c}{\textit{In-context: one model for all tasks}} \\
\cmidrule(lr){1-22}
PIC-Cat \cite{fang2023pic} & NeurIPS'23 & 3.2 & 3.6 & 4.6 & 4.9 & 5.5 & 4.3 & 3.9 & 4.6 & 5.3 & 6.0 & 6.8 & 5.3 & 10.0 & 11.4 & 13.8 & 16.9 & 18.6 & 14.1 & 79.0 & 70.2 \\
PIC-Sep \cite{fang2023pic} & NeurIPS'23 & 4.7 & 4.3 & 4.3 & 4.4 & 5.7 & 4.7 & 6.3 & 7.2 & 7.9 & 8.2 & 8.6 & 7.6 & 8.6 & 9.2 & 10.2 & 11.3 & 12.4 & 10.3 & 75.0 & 69.0 \\
PIC++-Cat \cite{liu2026picpp} & IJCV'26 & 4.5 & 3.3 & 3.7 & 4.6 & 5.4 & 4.3 & 3.8 & 4.3 & 5.1 & 5.6 & 6.7 & 5.1 & 9.7 & 11.6 & 12.8 & 15.9 & 18.0 & 13.6 & 85.3 & \ph \\
PIC++-Sep \cite{liu2026picpp} & IJCV'26 & 4.5 & 4.1 & 4.2 & 4.2 & 5.9 & 4.6 & 5.8 & 7.1 & 7.7 & 8.2 & 8.4 & 7.4 & 7.6 & 6.2 & 6.8 & 6.9 & 7.9 & 7.1 & 85.5 & \ph \\
PIC-Cat + MICAS$^{\dagger}$ \cite{shao2025micas} & CVPR'25 & 4.6 & 4.2 & 4.5 & 4.8 & 5.7 & 4.7 & 4.2 & 4.4 & 4.6 & 4.9 & 5.1 & 4.6 & 5.7 & 6.5 & 9.1 & 12.5 & 15.4 & 9.8 & 87.9 & \ph \\
PIC-Sep + MICAS$^{\dagger}$ \cite{shao2025micas} & CVPR'25 & 3.8 & 3.9 & 4.0 & 4.4 & 5.6 & 4.3 & 4.4 & 4.9 & 5.2 & 5.5 & 5.7 & 5.1 & 3.4 & 3.6 & 3.7 & 3.8 & 4.0 & 3.7 & 86.8 & \ph \\
PromptPath-Cat$^{\dagger}$ \cite{zhang2026promptpath} & arXiv'26 & 3.4 & 4.6 & 4.5 & 4.6 & 5.1 & 4.4 & 3.7 & 3.9 & 4.1 & 4.4 & 4.6 & 4.1 & 4.3 & 5.1 & 6.8 & 9.6 & 13.3 & 7.8 & \textbf{89.9} & \ph \\
PromptPath-Sep$^{\dagger}$ \cite{zhang2026promptpath} & arXiv'26 & 2.6 & 2.8 & 3.2 & 3.6 & 4.6 & 3.4 & 2.9 & \underline{3.2} & \underline{3.4} & \underline{3.6} & \underline{3.7} & \underline{3.3} & 2.5 & 2.7 & 2.7 & 2.8 & 2.9 & 2.7 & \underline{89.5} & \ph \\
DeformPIC \cite{lin2026deformpic} & CVPR'26 & \underline{2.2} & \underline{2.3} & \underline{2.5} & \underline{2.8} & \underline{3.9} & \underline{2.7} & \underline{2.8} & 3.3 & 3.6 & 3.8 & 3.9 & 3.5 & \underline{1.9} & \underline{1.9} & \underline{1.9} & \underline{2.0} & \underline{2.1} & \underline{2.0} & 83.9 & 73.4 \\
\midrule
\multicolumn{22}{c}{\textit{In-context, retrained with random-code labelling}} \\
\cmidrule(lr){1-22}
PIC-Cat + RC &  & 3.63 & 3.81 & 4.21 & 4.60 & 6.73 & 4.60 & 4.07 & 4.73 & 5.12 & 5.51 & 5.87 & 5.06 & 8.86 & 12.26 & 16.07 & 19.24 & 20.81 & 15.45 & 80.4 & 70.6 \\
DeformPIC + RC &  & 2.34 & 2.51 & 2.76 & 3.10 & 4.21 & 2.98 & 3.08 & 3.62 & 3.91 & 4.15 & 4.27 & 3.81 & 2.31 & 2.40 & 2.46 & 2.55 & 2.76 & 2.50 & 83.9 & \underline{73.5} \\
\midrule
\textbf{\ours} &  & \textbf{1.29} & \textbf{1.74} & \textbf{2.07} & \textbf{2.44} & \textbf{3.05} & \textbf{2.12} & \textbf{0.35} & \textbf{0.69} & \textbf{0.98} & \textbf{1.26} & \textbf{1.46} & \textbf{0.95} & \textbf{0.019} & \textbf{0.020} & \textbf{0.020} & \textbf{0.020} & \textbf{0.021} & \textbf{0.020} & 85.7 & \textbf{82.8} \\
\bottomrule
\end{tabular}
}
\end{table*}

\Cref{tab:s_indomain_full} extends \cref{tab:indomain} with additional task-specific and multitask reference models. Task-specific models use a separate model for each task. Multitask models share a backbone and use separate task heads. The multitask group includes variants with pre-trained backbones.

These reference models are shown in grey, and rankings are restricted to in-context methods. Per-point segmentation results for in-context methods follow the protocol in \cref{sec:s_protocol}.

\subsection{Out-of-domain results by difficulty}

\Cref{tab:s_levels_ood} provides per-level comparisons with PIC-Cat, PIC-Sep and DeformPIC on ModelNet40 In-Context and ScanObjectNN In-Context. Field-PIC achieves the lowest CD among the compared methods at all five difficulty levels for reconstruction, denoising and registration on both datasets.

\begin{table*}[t]
\caption{\textbf{Out-of-domain benchmarks by difficulty level} (\cd). All methods use prompts constructed from clean target point clouds. Baselines use their public checkpoints. No model is trained on either dataset.}
\label{tab:s_levels_ood}
\centering\scriptsize
\setlength{\tabcolsep}{2.6pt}
\begin{tabular}{lcccccc|cccccc|cccccc}
\toprule
& \multicolumn{6}{c|}{Reconstruction} & \multicolumn{6}{c|}{Denoising} & \multicolumn{6}{c}{Registration} \\
Method & L1 & L2 & L3 & L4 & L5 & avg & L1 & L2 & L3 & L4 & L5 & avg & L1 & L2 & L3 & L4 & L5 & avg \\
\midrule
\multicolumn{19}{l}{\textit{ScanObjectNN In-Context}} \\
PIC-Cat \cite{fang2023pic} & 7.76 & 6.14 & 6.78 & 7.53 & 8.50 & 7.34 & 6.58 & 7.84 & 9.03 & 10.39 & 11.43 & 9.05 & 11.35 & 15.00 & 19.55 & 26.39 & 25.21 & 19.50 \\
PIC-Sep \cite{fang2023pic} & 4.25 & 4.48 & 4.80 & 5.69 & 7.45 & 5.33 & 7.52 & 8.63 & 9.06 & 9.75 & 9.84 & 8.96 & 7.68 & 6.39 & 8.56 & 8.98 & 9.29 & 8.18 \\
DeformPIC \cite{lin2026deformpic} & 2.64 & 3.06 & 4.02 & 4.48 & 5.88 & 4.01 & 3.97 & 4.70 & 5.41 & 5.53 & 5.87 & 5.10 & 1.85 & 1.92 & 2.01 & 2.01 & 2.05 & 1.97 \\
Ours & \textbf{0.88} & \textbf{1.46} & \textbf{2.03} & \textbf{3.11} & \textbf{4.97} & \textbf{2.49} & \textbf{0.38} & \textbf{0.72} & \textbf{1.03} & \textbf{1.34} & \textbf{1.64} & \textbf{1.02} & \textbf{0.017} & \textbf{0.017} & \textbf{0.017} & \textbf{0.017} & \textbf{0.016} & \textbf{0.017} \\
\midrule
\multicolumn{19}{l}{\textit{ModelNet40 In-Context}} \\
PIC-Cat \cite{fang2023pic} & 5.83 & 5.22 & 5.61 & 5.84 & 7.41 & 5.98 & 5.10 & 5.84 & 6.64 & 7.60 & 8.37 & 6.71 & 7.17 & 8.77 & 15.81 & 19.63 & 23.49 & 14.97 \\
PIC-Sep \cite{fang2023pic} & 4.79 & 4.86 & 4.95 & 5.16 & 7.41 & 5.43 & 7.37 & 8.41 & 8.98 & 9.57 & 10.10 & 8.88 & 6.97 & 7.13 & 7.12 & 7.48 & 9.10 & 7.56 \\
DeformPIC \cite{lin2026deformpic} & 2.59 & 2.77 & 3.15 & 3.47 & 4.72 & 3.34 & 3.23 & 3.72 & 4.12 & 4.34 & 4.57 & 4.00 & 2.14 & 2.15 & 2.21 & 2.20 & 2.37 & 2.21 \\
Ours & \textbf{1.45} & \textbf{1.96} & \textbf{2.44} & \textbf{2.94} & \textbf{3.75} & \textbf{2.51} & \textbf{0.43} & \textbf{0.80} & \textbf{1.17} & \textbf{1.48} & \textbf{1.74} & \textbf{1.12} & \textbf{0.019} & \textbf{0.020} & \textbf{0.020} & \textbf{0.018} & \textbf{0.021} & \textbf{0.020} \\
\bottomrule
\end{tabular}
\end{table*}

\clearpage
\twocolumn
\subsection{Task compositions by difficulty}
\label{sec:s_composition_levels}

\Cref{tab:s_denoise_seg_levels,tab:s_reconstruction_seg_levels} provide the per-level results for the two task compositions in \cref{tab:rules}. Denoising + segmentation uses five noise levels, and reconstruction + segmentation uses five sparsity levels, with 400 episodes per level. Their averages are reported in \cref{tab:rules}.

\begin{table*}[t]
\caption{\textbf{Denoising + segmentation by difficulty level.} Each level contains 400 episodes. Best and second-best model scores are bold and underlined. Nearest-neighbour transfer is excluded from ranking.}
\label{tab:s_denoise_seg_levels}
\centering\scriptsize
\setlength{\tabcolsep}{1.5pt}
\begin{tabular*}{\textwidth}{@{\extracolsep{\fill}}lcccccc|cccccc|cccccc@{}}
\toprule
& \multicolumn{6}{c|}{deletion F1 $\uparrow$} & \multicolumn{6}{c|}{Label accuracy $\uparrow$} & \multicolumn{6}{c}{mIoU $\uparrow$} \\
Method & L1 & L2 & L3 & L4 & L5 & avg & L1 & L2 & L3 & L4 & L5 & avg & L1 & L2 & L3 & L4 & L5 & avg \\
\midrule
\rowcolor{gray!20}
Nearest-neighbour transfer & 25.7 & 39.7 & 49.0 & 57.7 & 64.7 & 47.3 & 48.1 & 42.0 & 36.0 & 32.5 & 28.1 & 37.3 & 36.6 & 32.9 & 28.3 & 25.2 & 22.3 & 29.1 \\
PIC-Cat & 14.2 & 26.4 & 36.1 & 44.3 & 51.5 & 34.5 & 18.7 & 17.2 & 16.2 & 15.9 & 15.4 & 16.7 & 10.5 & 10.2 & 9.7 & 9.6 & 9.3 & 9.9 \\
PIC-Sep & 12.9 & 24.0 & 30.6 & 38.4 & 43.7 & 29.9 & 19.3 & 18.3 & 18.3 & 17.6 & \underline{18.4} & 18.4 & 9.7 & 9.6 & 9.4 & 9.1 & 9.5 & 9.4 \\
DeformPIC & 12.8 & 27.1 & 38.1 & 47.6 & 56.1 & 36.3 & 18.4 & 12.4 & 11.0 & 10.2 & 10.1 & 12.4 & 8.5 & 6.0 & 5.4 & 5.1 & 5.0 & 6.0 \\
PIC-Cat + RC & \underline{22.5} & \underline{37.0} & \underline{48.9} & \underline{59.1} & \underline{67.3} & \underline{47.0} & \underline{31.8} & \underline{23.4} & \underline{19.5} & \underline{18.5} & 17.6 & \underline{22.2} & \underline{25.6} & \underline{18.5} & \underline{14.9} & \underline{13.9} & \underline{13.2} & \underline{17.2} \\
DeformPIC + RC & 20.6 & 35.3 & 46.2 & 56.7 & 64.4 & 44.7 & 23.9 & 16.1 & 13.5 & 12.1 & 10.9 & 15.3 & 17.0 & 11.3 & 9.4 & 8.3 & 7.4 & 10.7 \\
\textbf{\ours} & \textbf{79.7} & \textbf{80.2} & \textbf{82.1} & \textbf{83.1} & \textbf{82.3} & \textbf{81.5} & \textbf{87.8} & \textbf{85.7} & \textbf{85.9} & \textbf{84.4} & \textbf{79.6} & \textbf{84.7} & \textbf{77.5} & \textbf{76.6} & \textbf{76.1} & \textbf{75.4} & \textbf{69.6} & \textbf{75.0} \\
\bottomrule
\end{tabular*}
\end{table*}

\begin{table*}[t]
\caption{\textbf{Reconstruction + segmentation by difficulty level.} Each level contains 400 episodes. Best and second-best model scores are bold and underlined.}
\label{tab:s_reconstruction_seg_levels}
\centering\scriptsize
\setlength{\tabcolsep}{1.5pt}
\begin{tabular*}{\textwidth}{@{\extracolsep{\fill}}lcccccc|cccccc|cccccc@{}}
\toprule
& \multicolumn{6}{c|}{CD$\times10^3$ $\downarrow$} & \multicolumn{6}{c|}{Label accuracy $\uparrow$} & \multicolumn{6}{c}{mIoU $\uparrow$} \\
Method & L1 & L2 & L3 & L4 & L5 & avg & L1 & L2 & L3 & L4 & L5 & avg & L1 & L2 & L3 & L4 & L5 & avg \\
\midrule
PIC-Cat & 7.86 & 4.62 & 4.78 & 5.37 & 7.18 & 5.96 & 40.3 & 42.2 & 42.0 & 41.1 & 42.9 & 41.7 & 19.5 & 20.2 & 20.1 & 19.0 & 20.2 & 19.8 \\
PIC-Sep & 3.73 & 3.64 & 3.97 & 4.46 & 6.53 & 4.47 & 39.8 & 41.4 & 39.3 & 38.8 & 40.4 & 40.0 & 19.4 & 20.4 & 19.6 & 18.4 & 19.6 & 19.5 \\
DeformPIC & \underline{2.13} & \underline{2.25} & \underline{2.61} & \underline{3.09} & \underline{4.70} & \underline{2.96} & 44.9 & 45.3 & 43.4 & 43.1 & 45.8 & 44.5 & 19.5 & 19.6 & 18.9 & 18.7 & 20.5 & 19.5 \\
PIC-Cat + RC & 5.57 & 4.08 & 4.47 & 5.12 & 7.78 & 5.40 & \underline{79.5} & \underline{83.1} & \underline{81.1} & \underline{79.5} & \underline{76.3} & \underline{79.9} & \underline{60.6} & \underline{65.5} & \underline{61.8} & \underline{60.4} & \underline{56.2} & \underline{60.9} \\
DeformPIC + RC & 2.37 & 2.44 & 2.91 & 3.59 & 5.13 & 3.29 & 66.9 & 69.0 & 67.1 & 65.6 & 64.4 & 66.6 & 46.5 & 48.3 & 46.6 & 46.1 & 42.9 & 46.1 \\
\textbf{\ours} & \textbf{1.01} & \textbf{1.56} & \textbf{2.07} & \textbf{2.70} & \textbf{3.89} & \textbf{2.25} & \textbf{91.8} & \textbf{93.1} & \textbf{91.5} & \textbf{89.6} & \textbf{81.7} & \textbf{89.6} & \textbf{80.6} & \textbf{82.4} & \textbf{79.7} & \textbf{76.7} & \textbf{65.5} & \textbf{77.0} \\
\bottomrule
\end{tabular*}
\end{table*}

\section{More qualitative results}
\label{sec:s_qual}

\begin{figure*}[p]
\centering
\includegraphics[width=0.92\linewidth]{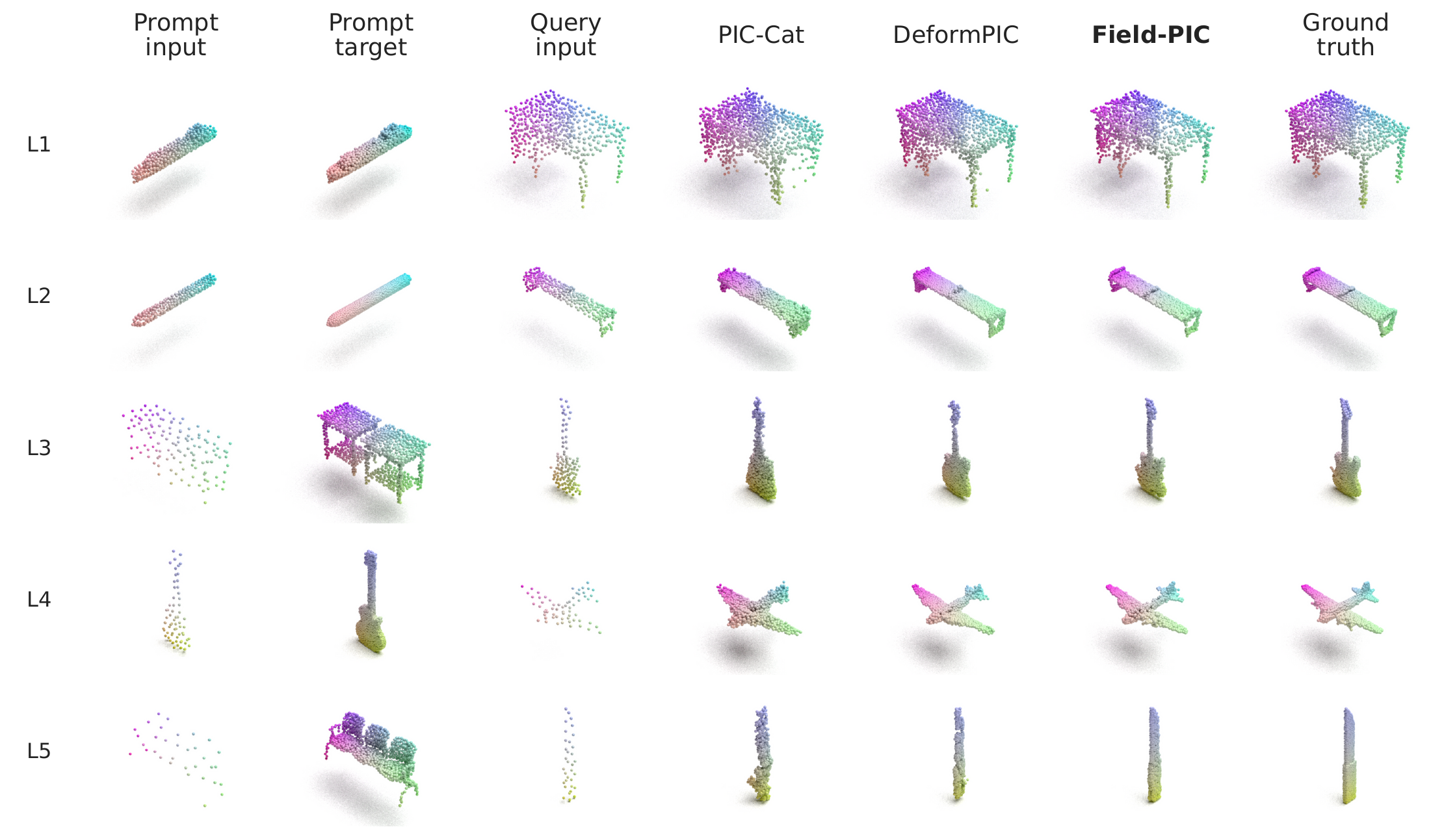}
\caption{\textbf{ShapeNet In-Context: reconstruction.} Selected examples at all five difficulty levels, ordered from L1 to L5. Each row shows a sparse prompt and its dense target, a sparse query, the model outputs, and the query ground truth. Colours indicate spatial position.}
\label{fig:s_benchmark_examples}
\label{fig:s_reconstruction}
\end{figure*}

\begin{figure*}[p]
\centering
\includegraphics[width=0.92\linewidth]{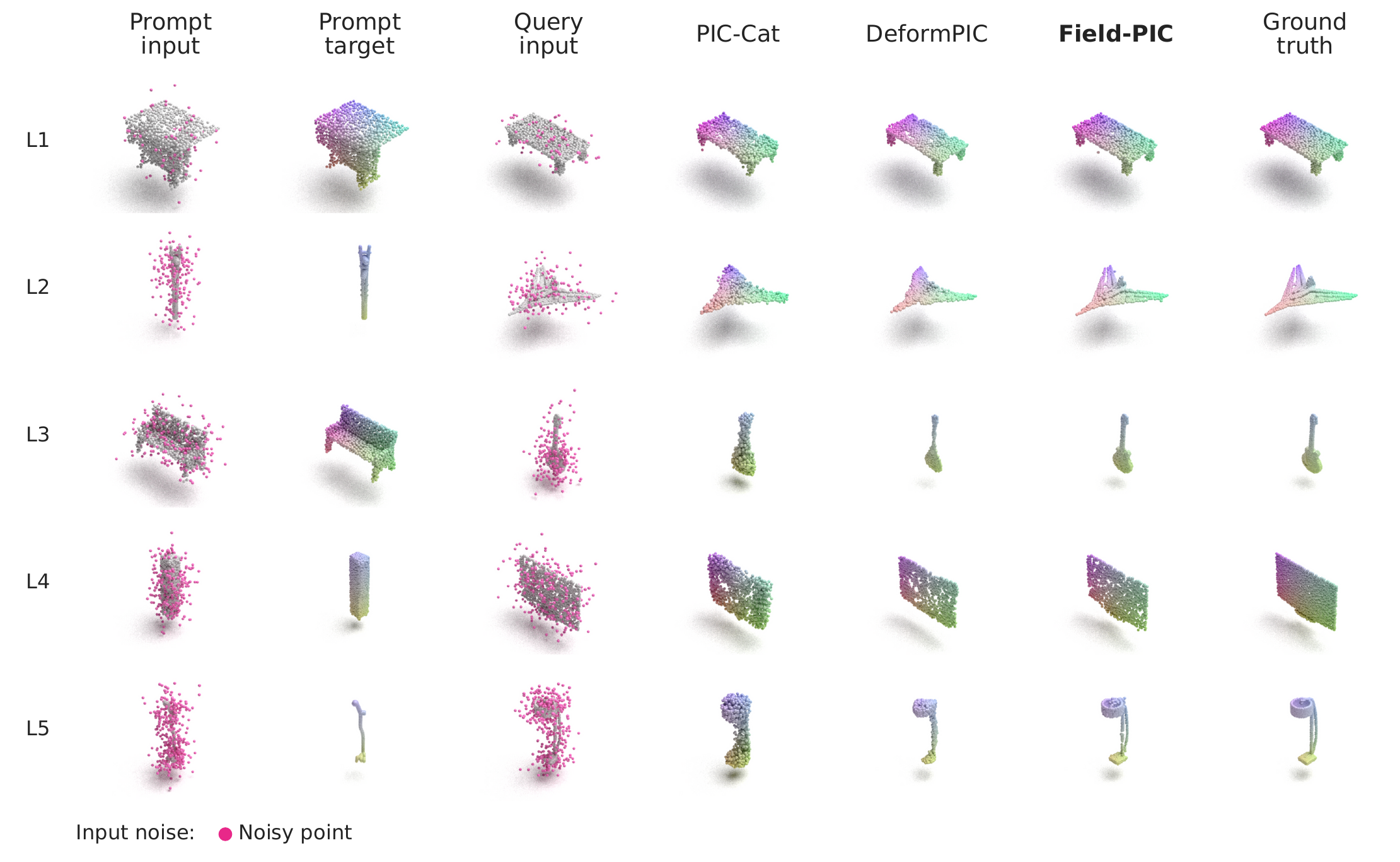}
\caption{\textbf{ShapeNet In-Context: denoising.} Selected examples at all five noise levels, ordered from L1 to L5. Pink identifies perturbed points in the prompt and query inputs. Model outputs and ground truth use spatial colours.}
\label{fig:s_denoising}
\end{figure*}

\begin{figure*}[p]
\centering
\includegraphics[width=0.92\linewidth]{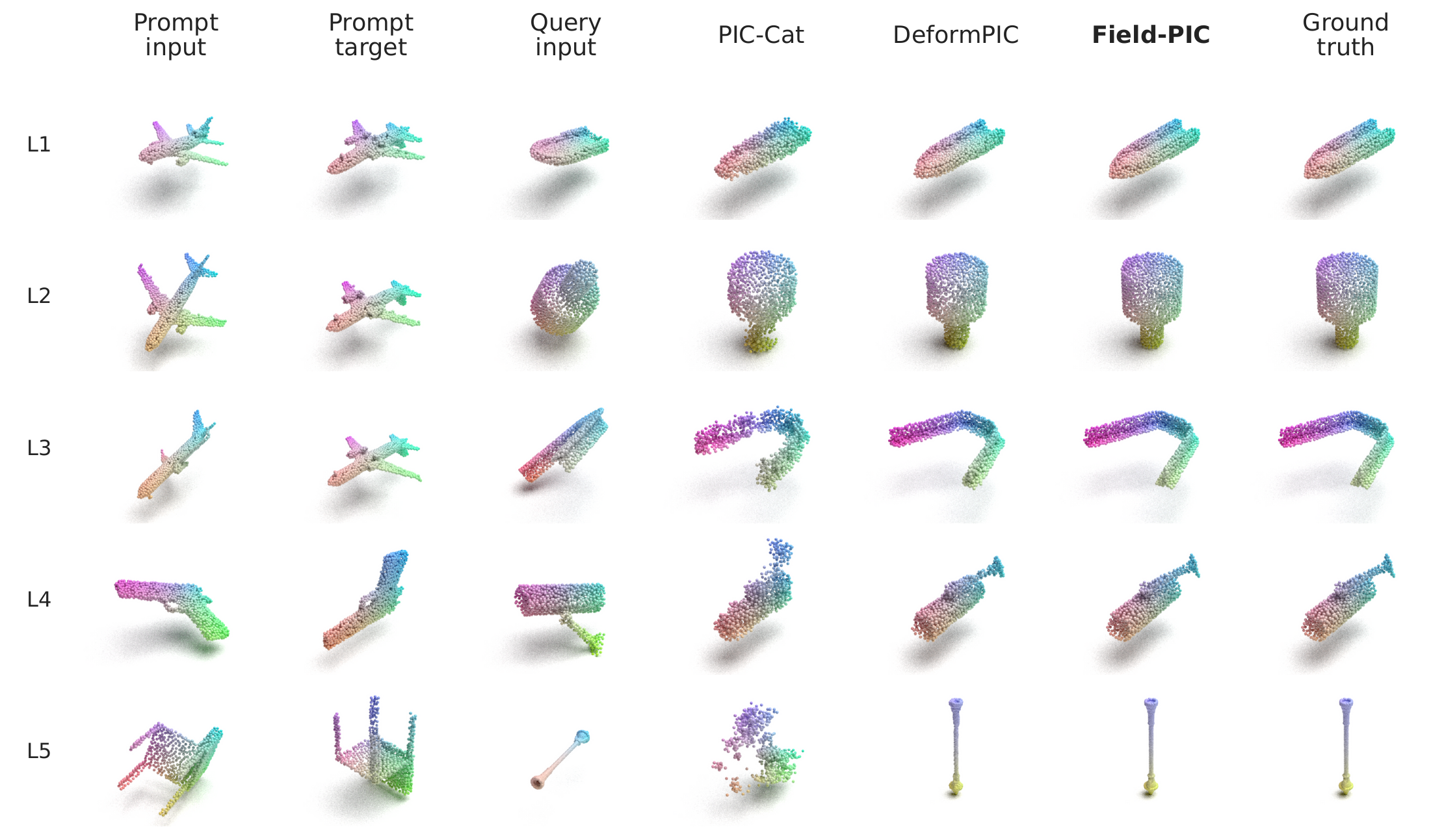}
\caption{\textbf{ShapeNet In-Context: registration.} Selected examples at all five difficulty levels, ordered from L1 to L5. The prompt demonstrates the rotation shared with the query. Colours indicate spatial position.}
\label{fig:s_registration}
\end{figure*}

\begin{figure*}[p]
\centering
\includegraphics[width=0.92\linewidth]{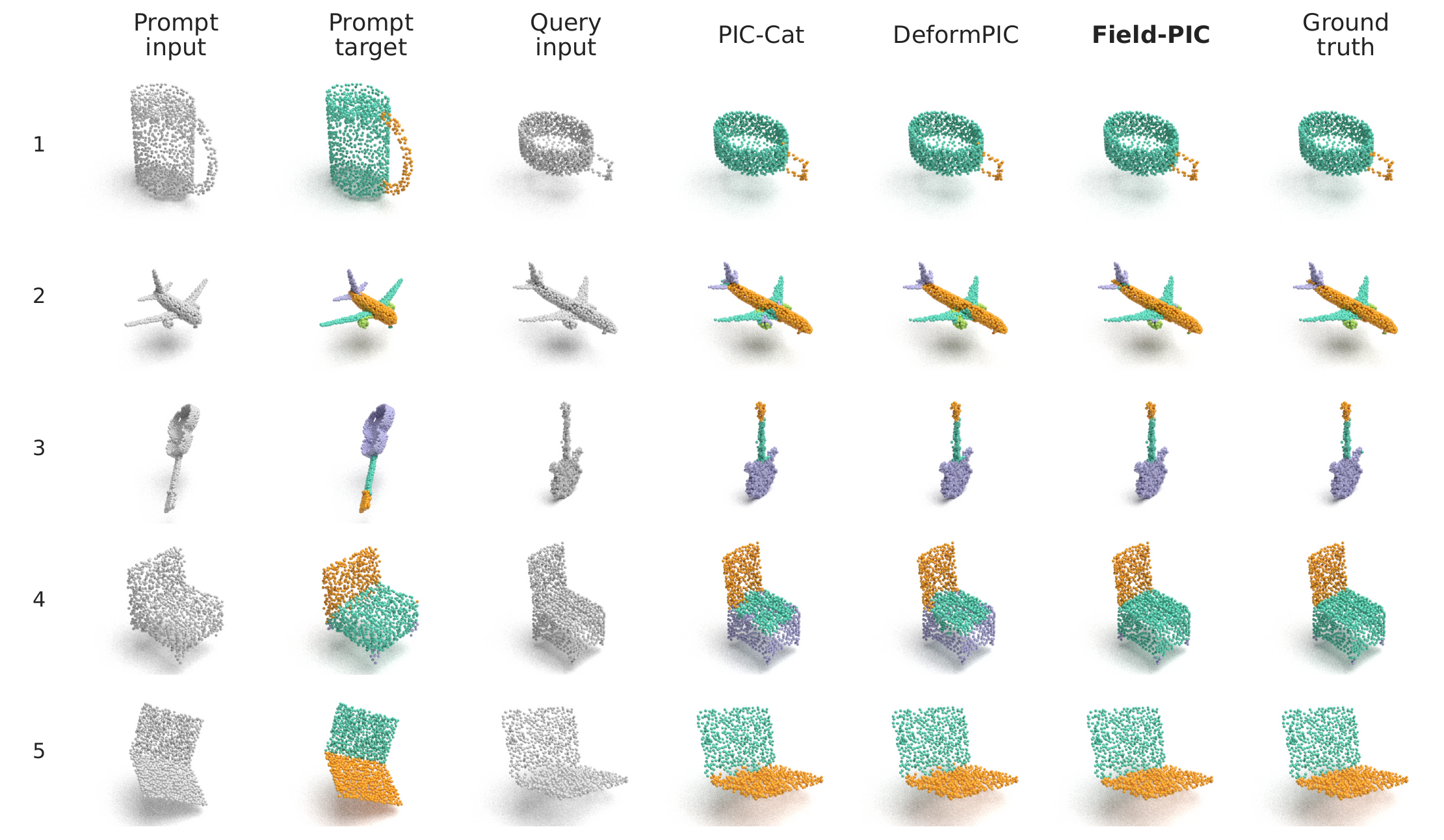}
\caption{\textbf{ShapeNet In-Context: part segmentation.} Five selected examples from different object categories. Colours in the prompt targets, predictions and ground truths indicate part labels.}
\label{fig:s_segmentation}
\end{figure*}

\begin{figure*}[p]
\centering
\includegraphics[width=0.92\linewidth]{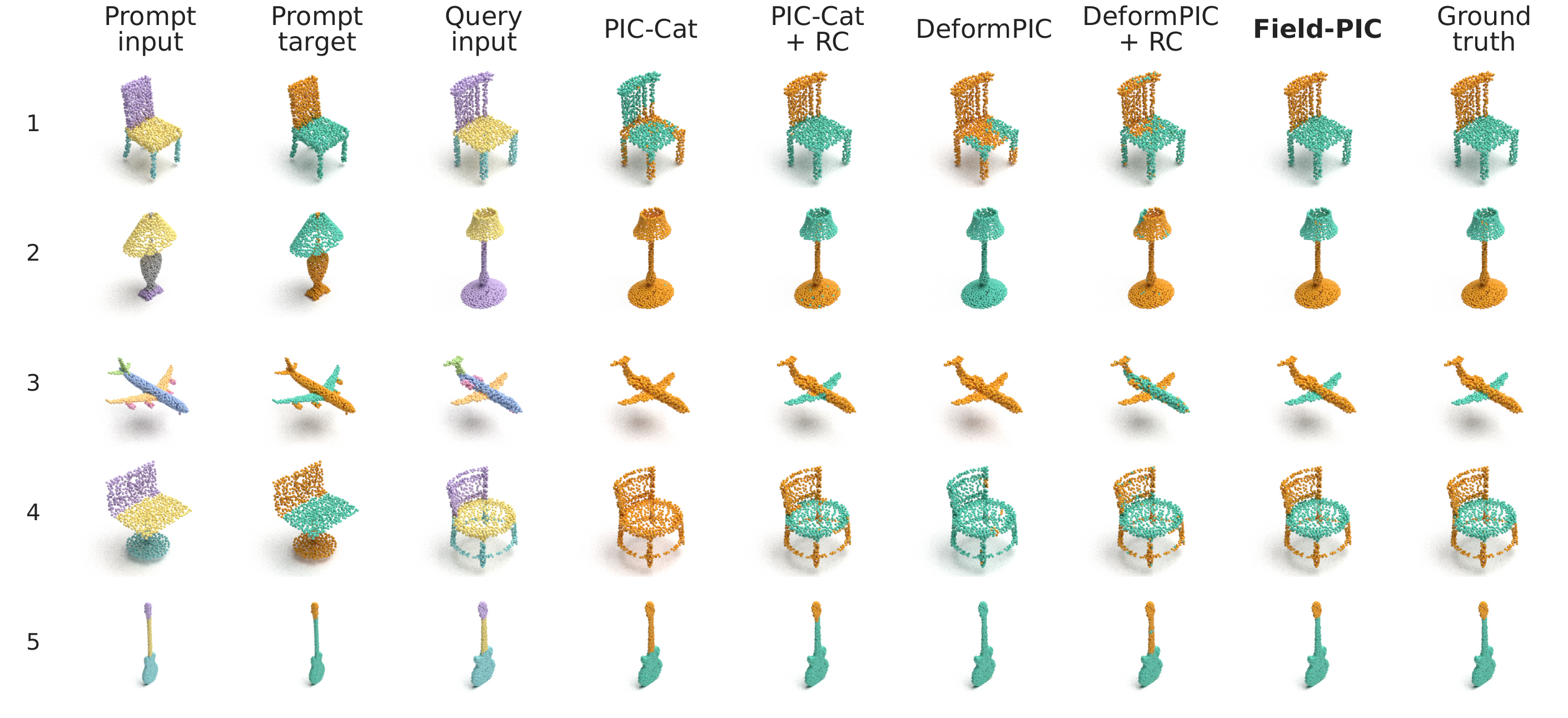}
\caption{\textbf{ShapeNet In-Context Rules: part merging.} Five selected examples. Input colours identify the original parts. Target and output colours indicate the prompt-defined groups. PIC-Cat and DeformPIC, including their +RC variants, receive label-coded prompt targets. Their decoded labels colour the query input points.}
\label{fig:s_merging}
\end{figure*}

\begin{figure*}[p]
\centering
\includegraphics[width=0.92\linewidth]{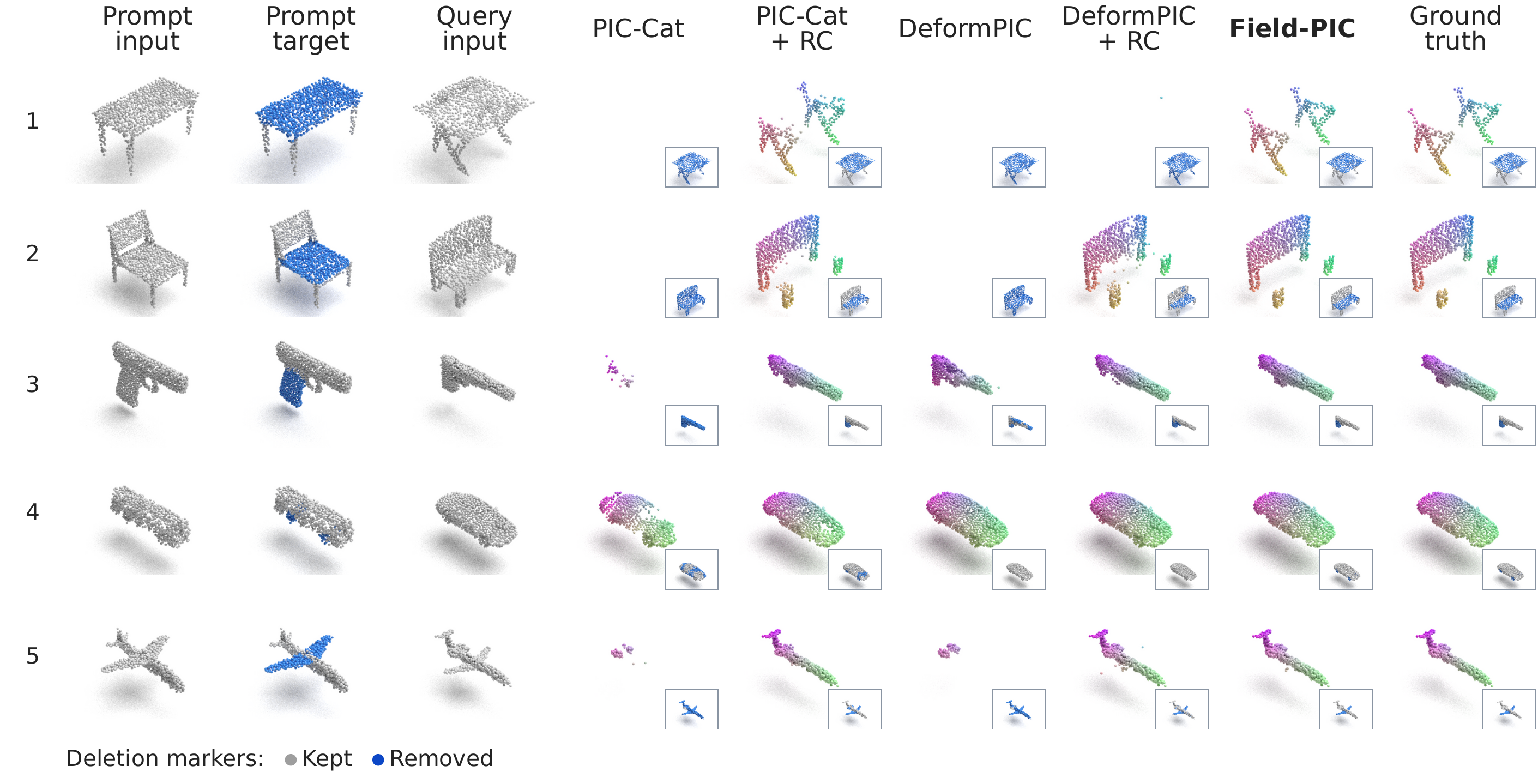}
\caption{\textbf{ShapeNet In-Context Rules: part removal.} Five selected examples. Blue marks the part designated for removal in each prompt target. For PIC-Cat and DeformPIC, including their +RC variants, the main panels show query input points retained according to the decoded labels. Field-PIC panels show the predicted positions of retained points. Lower-right insets show the full query with retained points in grey and removed points in blue. The insets show predicted decisions in model columns and true decisions in the ground-truth column.}
\label{fig:s_rule_examples}
\label{fig:s_removal}
\end{figure*}

\begin{figure*}[p]
\centering
\includegraphics[width=0.92\linewidth]{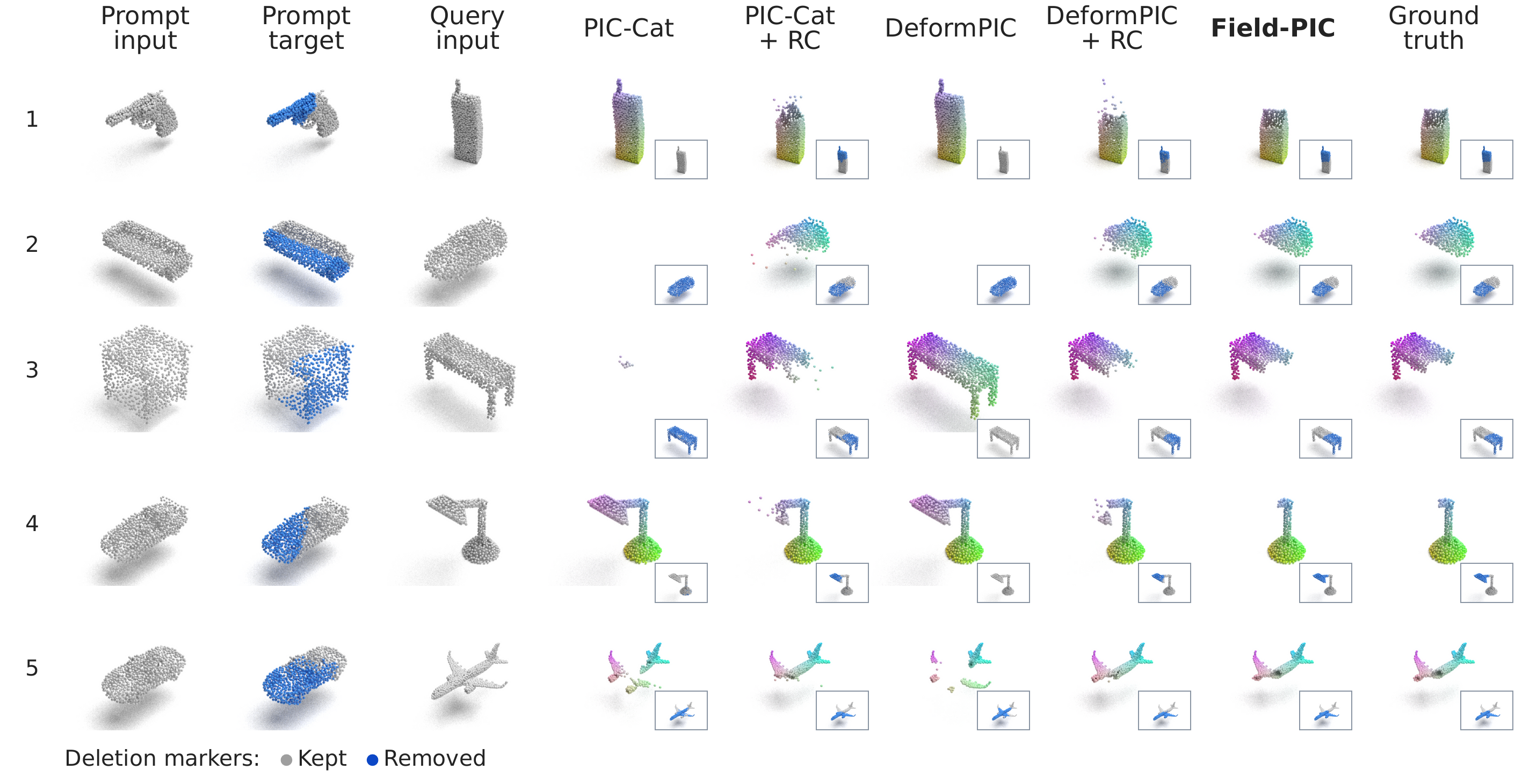}
\caption{\textbf{ShapeNet In-Context Rules: region cropping.} Five selected examples. Blue marks the region designated for removal in each prompt target. For PIC-Cat and DeformPIC, including their +RC variants, the main panels show query input points retained according to the decoded labels. Field-PIC panels show the predicted positions of retained points. Lower-right insets show the full query with retained points in grey and removed points in blue. The insets show predicted decisions in model columns and true decisions in the ground-truth column.}
\label{fig:s_cropping}
\end{figure*}

\begin{figure*}[p]
\centering
\includegraphics[width=0.92\linewidth]{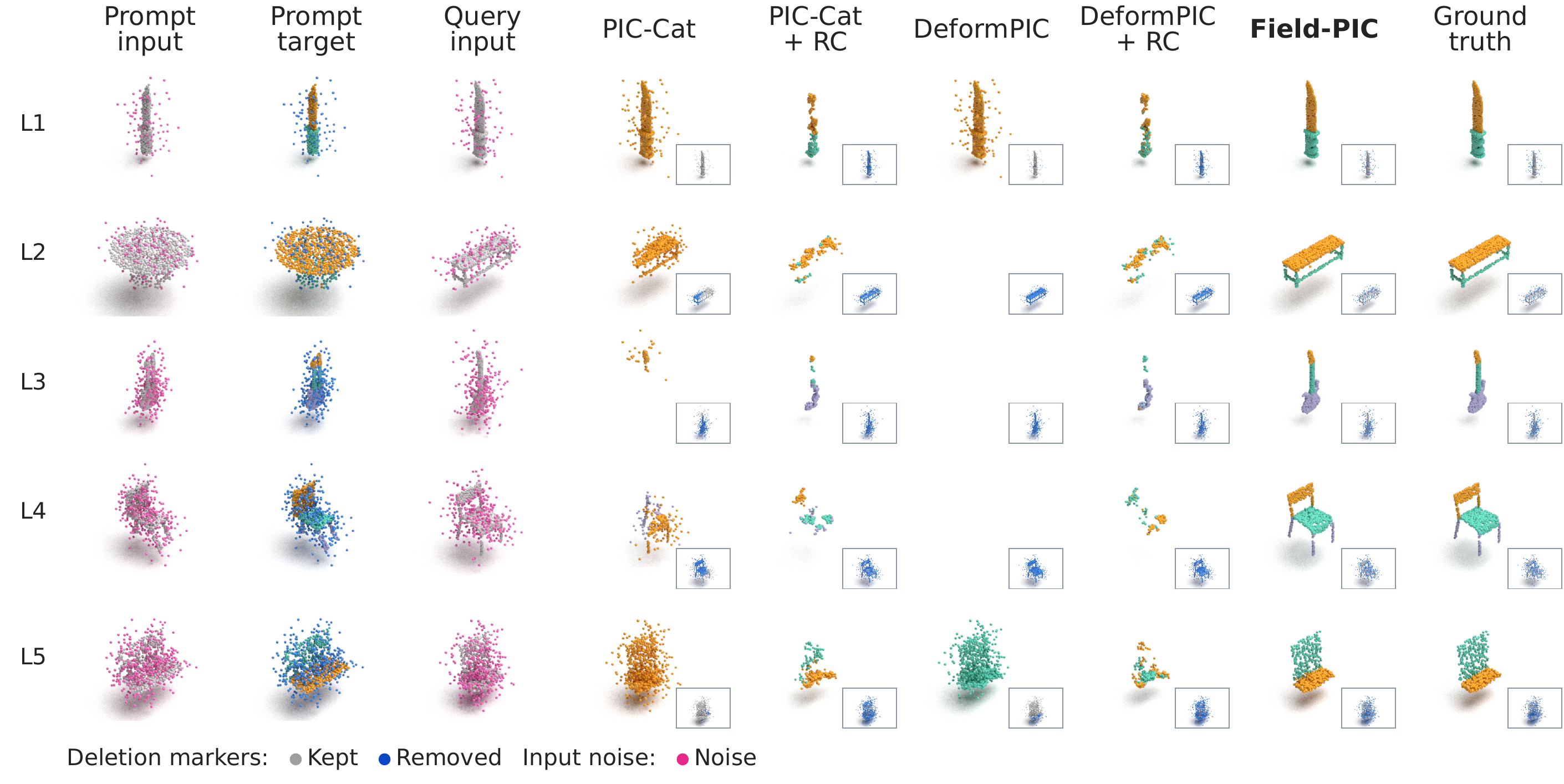}
\caption{\textbf{ShapeNet In-Context Rules: joint denoising and segmentation.} Selected examples at all five noise levels, ordered from L1 to L5. Pink marks noise in the inputs. Prompt targets mark these points in blue and assign part colours to the remaining points. For PIC-Cat and DeformPIC, including their +RC variants, the main panels show query input points retained according to the decoded labels. Field-PIC panels show the predicted positions of retained points. Output colours indicate part labels. Lower-right insets show the full query with retained points in grey and removed points in blue. The insets show predicted decisions in model columns and true decisions in the ground-truth column.}
\label{fig:s_joint}
\end{figure*}

\begin{figure*}[p]
\centering
\includegraphics[width=0.92\linewidth]{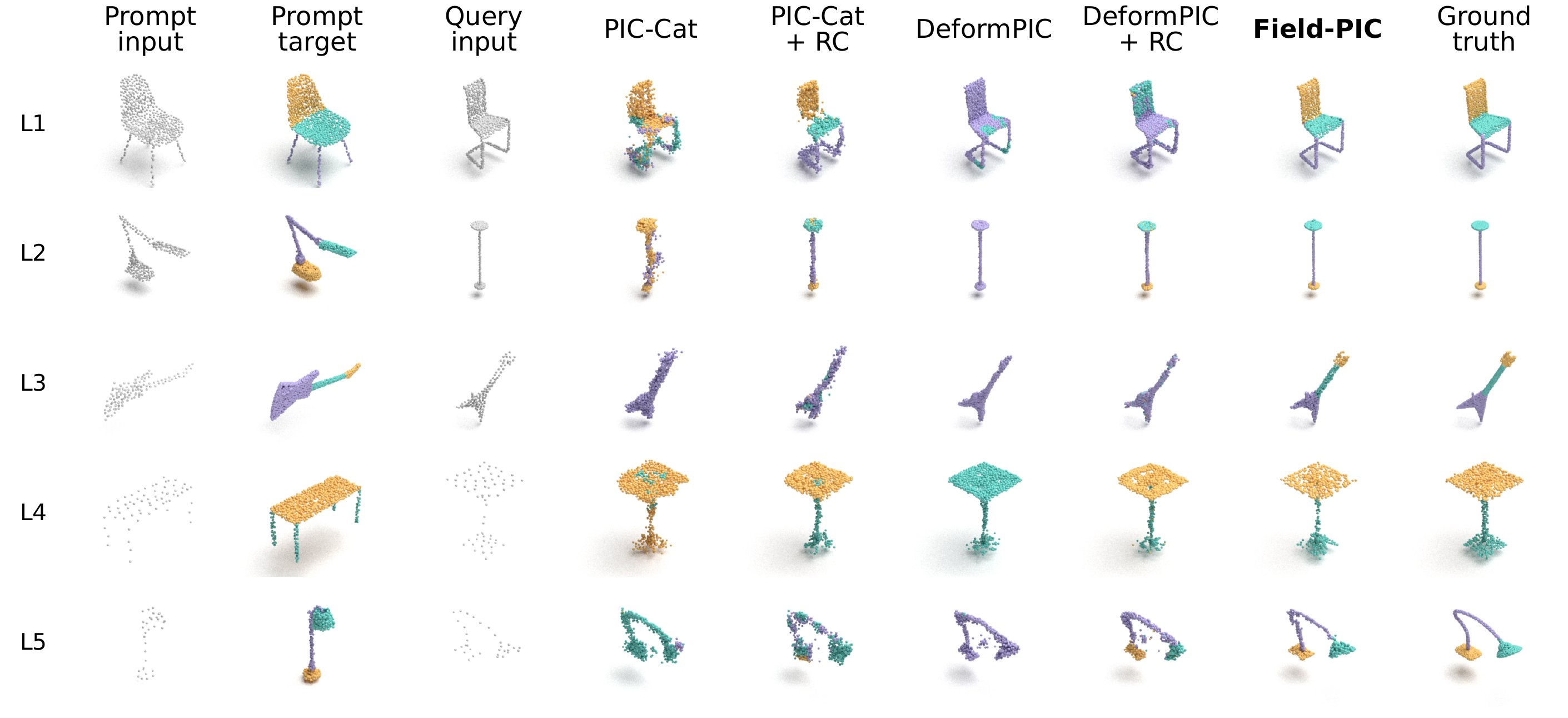}
\caption{\textbf{ShapeNet In-Context Rules: joint reconstruction and segmentation.} Selected examples at all five difficulty levels, ordered from L1 to L5. Each row shows a sparse prompt and its dense labelled target, a sparse query, the model outputs, and the dense query ground truth. Output colours indicate part labels.}
\label{fig:s_joint_reconstruction}
\end{figure*}

\paragraph{Task and difficulty coverage.}
\Cref{fig:s_reconstruction,fig:s_denoising,fig:s_registration,fig:s_segmentation} provide selected examples for all four ShapeNet In-Context tasks, with reconstruction, denoising and registration covering levels L1--L5. \Cref{fig:s_merging,fig:s_removal,fig:s_cropping,fig:s_joint,fig:s_joint_reconstruction} cover all five ShapeNet In-Context Rules tasks, including both joint tasks at all five difficulty levels. Part segmentation, part removal, part merging and region cropping have no difficulty levels. Each is illustrated with five examples.

\begin{figure*}[p]
\centering
\includegraphics[width=0.92\linewidth]{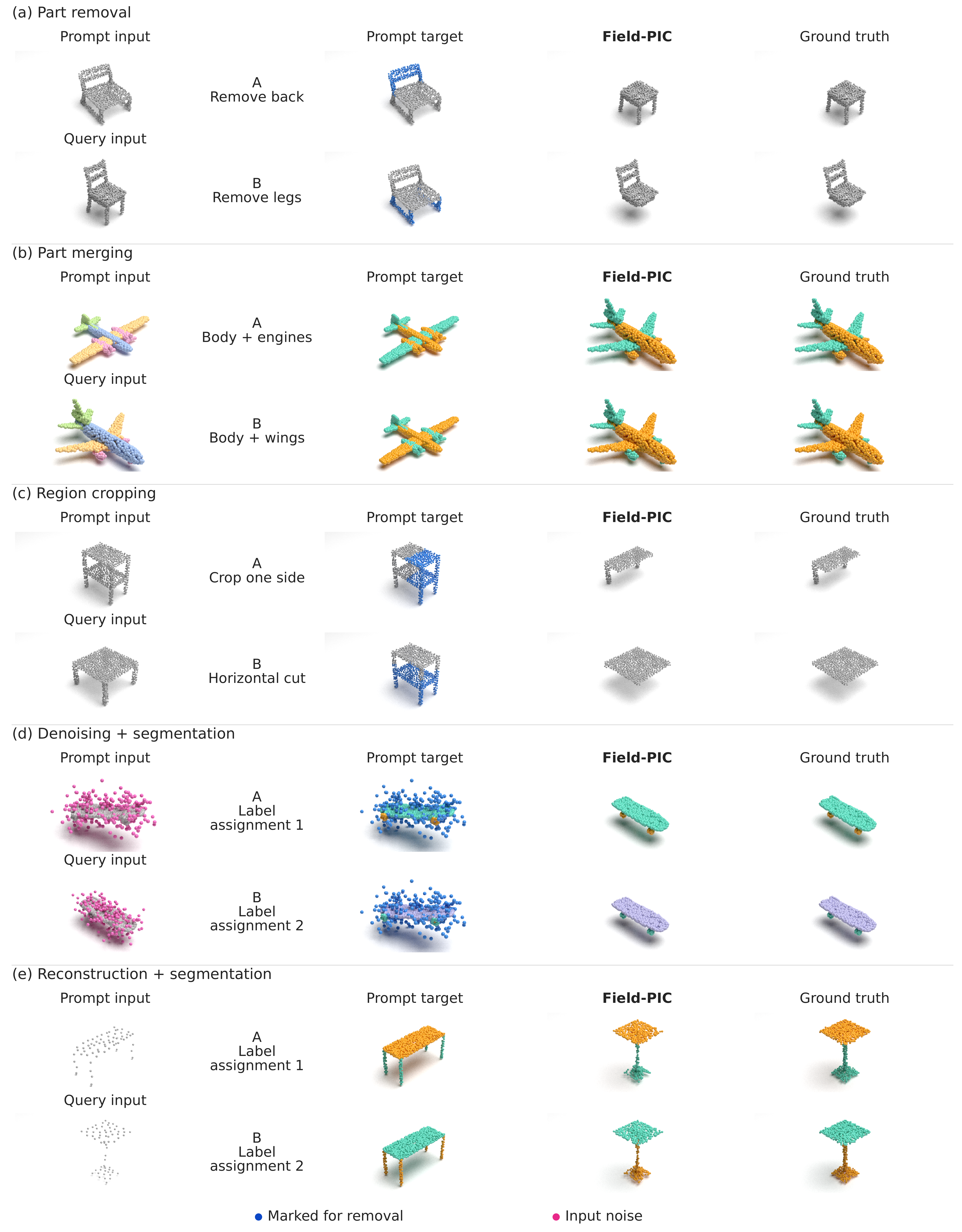}
\caption{\textbf{Same query, different prompt-defined rules.} Each panel holds the prompt and query inputs fixed while comparing two demonstrations, A and B. (a) Remove the chair back or legs. (b) Group the airplane body with the engines in A or the wings in B (orange), with the remaining parts in a second group (green). Input colours identify the original parts. (c) Use a vertical cropping plane in A and a horizontal plane in B. (d) Remove the same noise points while following two different part-to-code assignments. (e) Reconstruct the same shape from sparse inputs while following two different part-to-code assignments. Blue marks removal in prompt targets. Pink marks noise in inputs.}
\label{fig:s_paired_prompts}
\end{figure*}

\paragraph{Same query, different prompts.}
\Cref{fig:s_paired_prompts} compares two valid demonstrations for all five rule tasks. Within each pair, the prompt input, query input, codebook and designated removal code are fixed. The demonstrations specify different parts to remove, part groupings or spatial regions to retain. For joint denoising and segmentation, both demonstrations remove the same noise points but assign different codes to the parts. For joint reconstruction and segmentation, both demonstrations reconstruct the same shape but assign different codes to the parts.

\section{Failure cases}
\label{sec:s_failure_cases}

\begin{figure*}[p]
\centering
\includegraphics[width=0.92\linewidth]{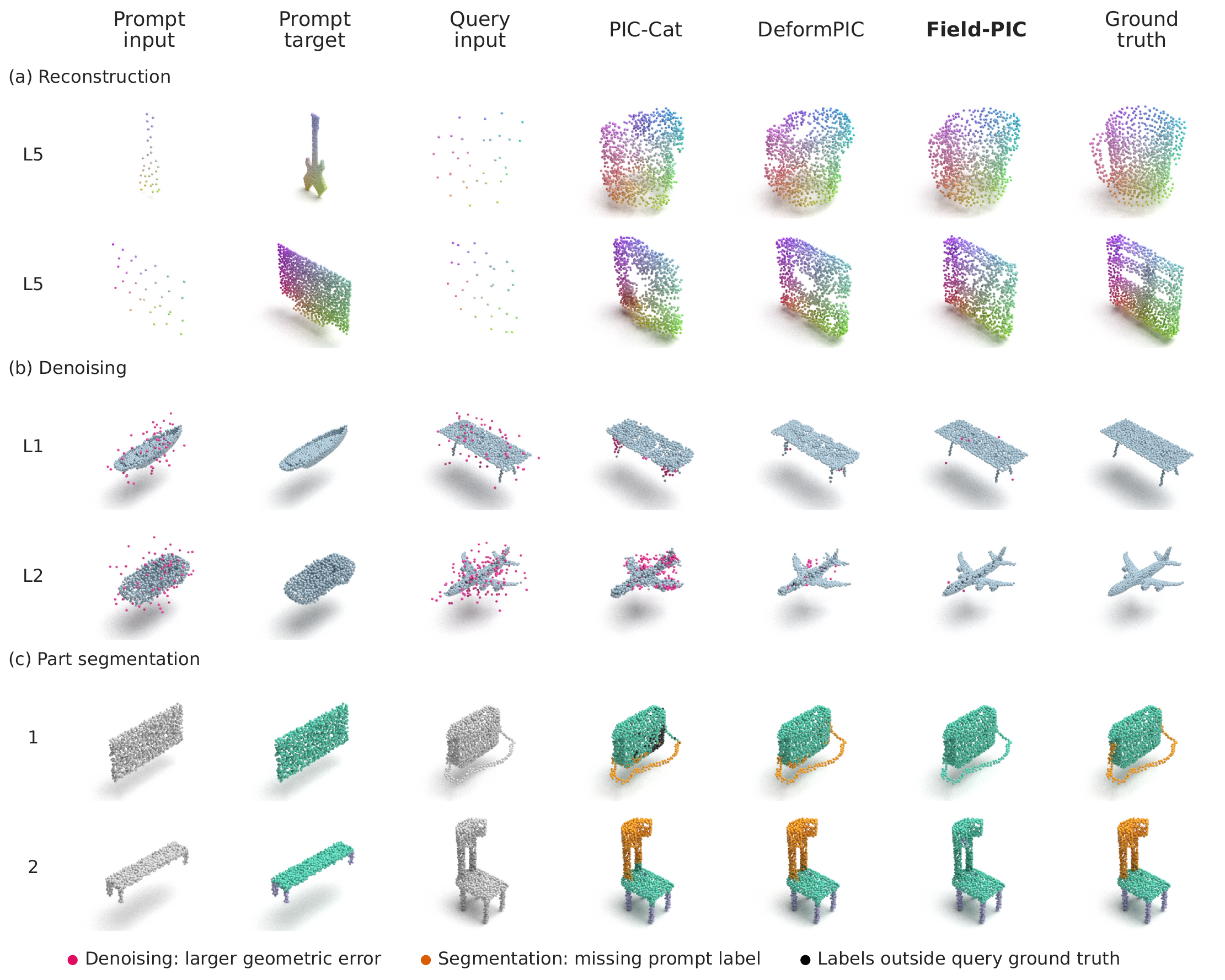}
\caption{\textbf{Failure cases on ShapeNet In-Context.} All methods use the same prompt and query within each row. (a) Reconstruction from 33 observed query points at L5. Colours indicate spatial position. (b) Residual errors after denoising. Pink marks points whose distance to the nearest point in the clean target exceeds 0.06, using the same criterion for all methods. (c) Part segmentation with labels absent from the prompt. Colours denote part labels. Orange identifies the query part whose label is absent from the prompt, and black in predictions denotes labels outside the query ground-truth label set.}
\label{fig:s_failure_cases}
\end{figure*}

\Cref{fig:s_failure_cases} illustrates errors in sparse-query reconstruction, denoising and part segmentation, with PIC-Cat and DeformPIC shown for comparison.

\paragraph{Sparse-query reconstruction.}
At L5, the query contains only 33 observed points. Field-PIC reconstructs the overall shapes, but the mug handle's opening and the bookshelf's internal divisions are not clearly recovered (\cref{fig:s_failure_cases}a). This loss of detail likely reflects the limited local geometric evidence available for field transfer when the query is extremely sparse.

\paragraph{Residual noise.}
Field-PIC removes most of the perturbations in the airplane and table examples while preserving their overall geometry. A few displaced points remain near or outside the surface (\cref{fig:s_failure_cases}b).

\paragraph{Missing part labels in the prompt.}
The prompts in \cref{fig:s_failure_cases}c contain no labelled examples of the bag handle or chair backrest. Field-PIC assigns these query regions to other part labels, while PIC-Cat and DeformPIC correctly label much of each region. Under random prompt sampling for fixed-label segmentation, 19\% of test episodes contain query part labels absent from the prompt. Points with these labels account for 3.6\% of all query points. Field-PIC and DeformPIC achieve per-point accuracies of 3.9\% and 69.5\%, respectively, on this subset.

Matching the benchmark labels for these parts requires information beyond the demonstrated assignments. A model can infer the segmentation task and draw on category-specific part-label associations learned during training. The PIC-Cat and DeformPIC results are consistent with this explanation. Field-PIC's field transfer relies on the prompt's attribute samples, which provide no direct label assignment for the unrepresented parts.

The intended output convention can differ between fixed-label segmentation and prompt-defined editing. When the prompt specifies the output label set, predictions that stay within that set can be consistent with the intended editing rule. We are exploring how to make Field-PIC more flexible and robust to incomplete prompts while preserving its ability to follow demonstrated labelling conventions.

\section{Computational costs}
\label{sec:s_compute}

\paragraph{Training cost.}
The estimated training cost for Field-PIC over 300 epochs is approximately 34 GPU-hours. The complete PIC-Cat + RC and DeformPIC + RC runs took approximately 50 and 20 hours of training time, respectively.

\paragraph{Inference efficiency.}
\Cref{tab:s_inference} reports parameter counts, inference latency and FLOPs for the four ShapeNet In-Context tasks. We evaluate all models on a single NVIDIA RTX PRO 6000 Blackwell Max-Q GPU with batch size one, FP32 weights and inputs, and TF32-enabled matrix operations. Each input point cloud is represented by a $1024\times3$ array and grouped into 64 patches of 32 points. We use the same 25 prompt--query pairs per task, balanced across the five difficulty levels for geometric tasks.

After 30 warm-up iterations, we time each pair five times with GPU synchronisation and report the mean latency. The timed pipeline includes input conversion, feature construction, patch grouping, prediction and output assembly, with prompt features recomputed for each pair. Geometric tasks produce a 1024-point output. The denoising measurement includes the reconstruction stage. For segmentation, timing includes label decoding for query points in sampled patches. Data loading, host-to-device transfer and metric computation are excluded.

We estimate FLOPs over the same pipeline, counting one multiply--add as two operations. The estimate includes matrix multiplications, convolutions, elementwise operations, normalisation, and distance calculations used in sampling and neighbour search. Random-number generation and the $3{\times}3$ pseudoinverse are excluded from the FLOP count.

\begin{table*}[!t]
\centering
\small
\setlength{\tabcolsep}{5pt}
\caption{\textbf{Inference efficiency on ShapeNet In-Context.} Measurements use the same local GPU and input pairs. Parameters are in millions, latency in milliseconds, and arithmetic cost in GFLOPs per query.}
\label{tab:s_inference}
\begin{tabular}{l r rr rr rr rr}
\toprule
\multirow{2}{*}{Method} & \multirow{2}{*}{Params (M)} & \multicolumn{2}{c}{Reconstruction} & \multicolumn{2}{c}{Denoising} & \multicolumn{2}{c}{Registration} & \multicolumn{2}{c}{Segmentation} \\
\cmidrule(lr){3-4}\cmidrule(lr){5-6}\cmidrule(lr){7-8}\cmidrule(lr){9-10}
 & & ms & GFLOPs & ms & GFLOPs & ms & GFLOPs & ms & GFLOPs \\
\midrule
PIC-Cat & 28.91 & 7.64 & 24.32 & 7.98 & 24.32 & 8.03 & 24.32 & 4.78 & 24.31 \\
PIC-Sep & 28.91 & 7.74 & 16.77 & 8.08 & 16.77 & 8.18 & 16.77 & 4.87 & 16.75 \\
DeformPIC & 29.87 & 7.70 & 9.93 & 8.05 & 9.93 & 8.10 & 9.93 & 4.80 & 9.91 \\
Field-PIC & 23.26 & 11.39 & 14.92 & 19.01 & 29.77 & 10.37 & 14.85 & 7.69 & 14.84 \\
\bottomrule
\end{tabular}
\end{table*}

\end{document}